%% file: main.tex
\documentclass[10pt,twocolumn,letterpaper]{article}

\usepackage{wacv}              

\input{preamble}

\definecolor{wacvblue}{rgb}{0.21,0.49,0.74}
\usepackage[pagebackref,breaklinks,colorlinks,allcolors=wacvblue]{hyperref}

\makeatletter
\renewcommand{\@fnsymbol}[1]{}
\makeatother

\def\wacvPaperID{243} 
\def\confName{WACV}
\def\confYear{2027}

\title{Parameter Efficient Domain Adaptive Object Detection via Noise-Guided Layer Selection}

\author{
    Tzuhsuan Huang \qquad I-Sheng Fang \qquad Pin-Yen Chiu \qquad Jun-Cheng Chen \\
    Research Center for Information Technology Innovation, Academia Sinica \\
\thanks{\scriptsize This research is supported partly by the National Science and Technology Council (NSTC), Taiwan under Grants NSTC-115-2628-E-001-001-MY2, NSTC-114-2634-F-002-004, 115-2634-F-001-007, and 115-2218-E-001-003 by Academia Sinica under Grants AS-IAIA-114-M10. We thank the National Center for High-performance Computing (NCHC) of National Applied Research Laboratories (NARLabs) in Taiwan for providing computational
and storage resources.}
}

\begin{document}
\maketitle
\input{sec/0_abstract}    
\input{sec/1_intro}
\input{sec/2_related}
\input{sec/3_method}

\input{sec/4_experiments}
\input{sec/5_conclusion}

{
    \small
    \bibliographystyle{ieeenat_fullname}
    \bibliography{main}
}

\appendix
\setcounter{table}{0}
\renewcommand{\thetable}{S.\arabic{table}}
\setcounter{figure}{0}    
\renewcommand{\thefigure}{S.\arabic{figure}}
\input{sec/6_appendix}

\end{document}

%% file: preamble.tex
\usepackage{algorithm}
\usepackage{algpseudocode}
\usepackage{multirow}

%% file: sec/0_abstract.tex
\begin{abstract}
Domain Adaptive Object Detection (DAOD) aims to adapt a detector trained on a labeled source domain so that it generalizes well to an unlabeled target domain with a different data distribution. Existing DAOD methods typically fine-tune the entire source model on the target domain, resulting in unnecessary parameter updates and increased GPU memory consumption. In contrast, we show that fine-tuning only a subset of backbone layers can achieve comparable or even superior performance. In this paper, we propose \textbf{N}oise-\textbf{G}uided \textbf{L}ayer \textbf{S}election, \textbf{NGLS}, to efficiently identify these layers. Specifically, we measure the stability of each backbone layer by assessing the similarity of its outputs on clean inputs and noise-injected inputs, and we select stable layers for fine-tuning. To demonstrate the effectiveness of NGLS, we integrate it into both Source-Free Object Detection (SFOD) and Unsupervised Domain Adaptive Object Detection (UDAOD) methods, which use different detectors such as Faster R-CNN (FRCNN) and Deformable DETR (DeDETR) as the base model. The experimental results demonstrate that our method significantly reduces the number of trainable parameters and GPU memory usage while maintaining comparable or even surpassing performance compared to baseline methods. For example, on the Cityscapes to Foggy Cityscapes adaptation, our method reduces 98\% of trainable parameters and 20\% of peak memory usage when adapting a DeDETR-based SFOD model, and improves the detection performance by 0.9\% mAP.
\end{abstract}

%% file: sec/1_intro.tex
\section{Introduction}
\label{sec:intro}

\begin{figure}
    \centering
    \captionsetup[subfigure]{justification=centering, margin={0cm, 0cm}}
    \subcaptionbox{Low similarity backbone layer}[0.45\textwidth]{%
        \begin{minipage}[t]{0.45\textwidth}
            \centering
            \includegraphics[height=2.4cm]{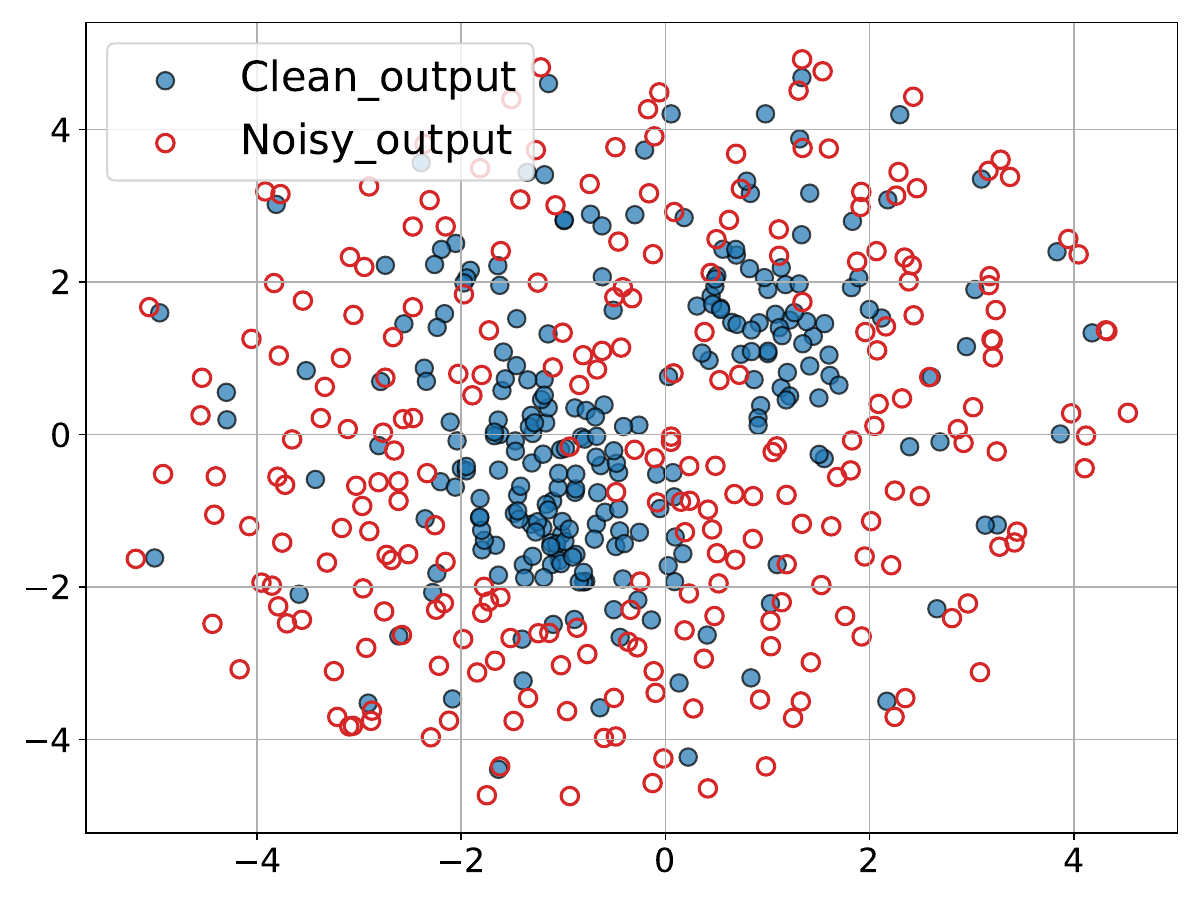}%
            \includegraphics[height=2.4cm]{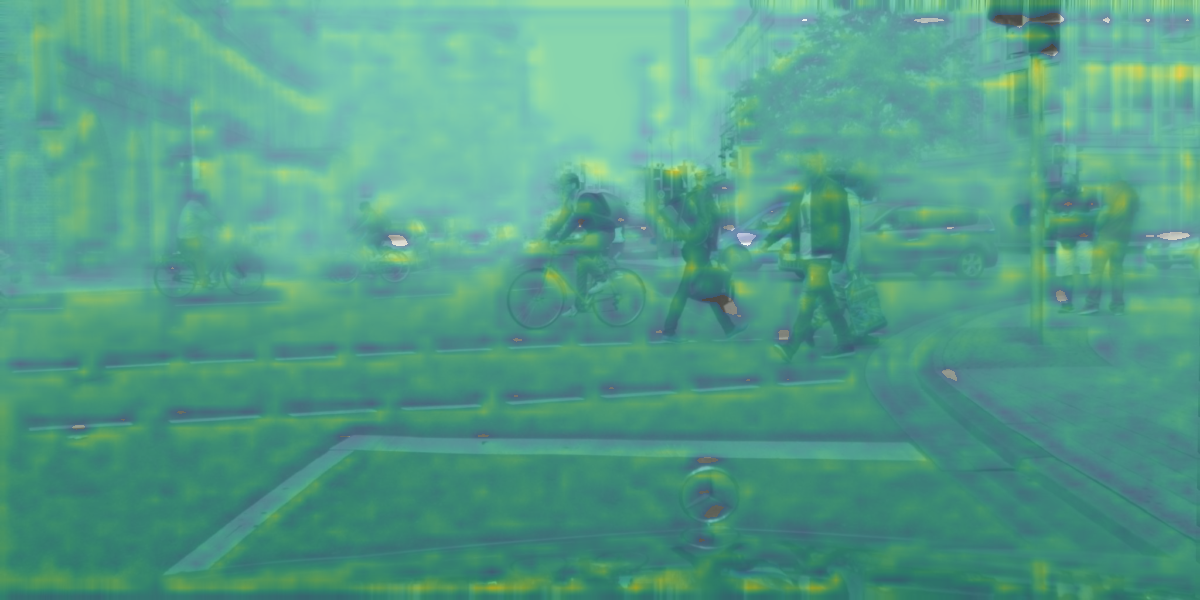}%
        \end{minipage}%
        \label{fig:vis_capture_lo}
    }
    \hspace{0.05\textwidth}
    \subcaptionbox{High similarity backbone layer}[0.45\textwidth]{%
        \begin{minipage}[t]{0.45\textwidth}
            \centering
            \includegraphics[height=2.4cm]{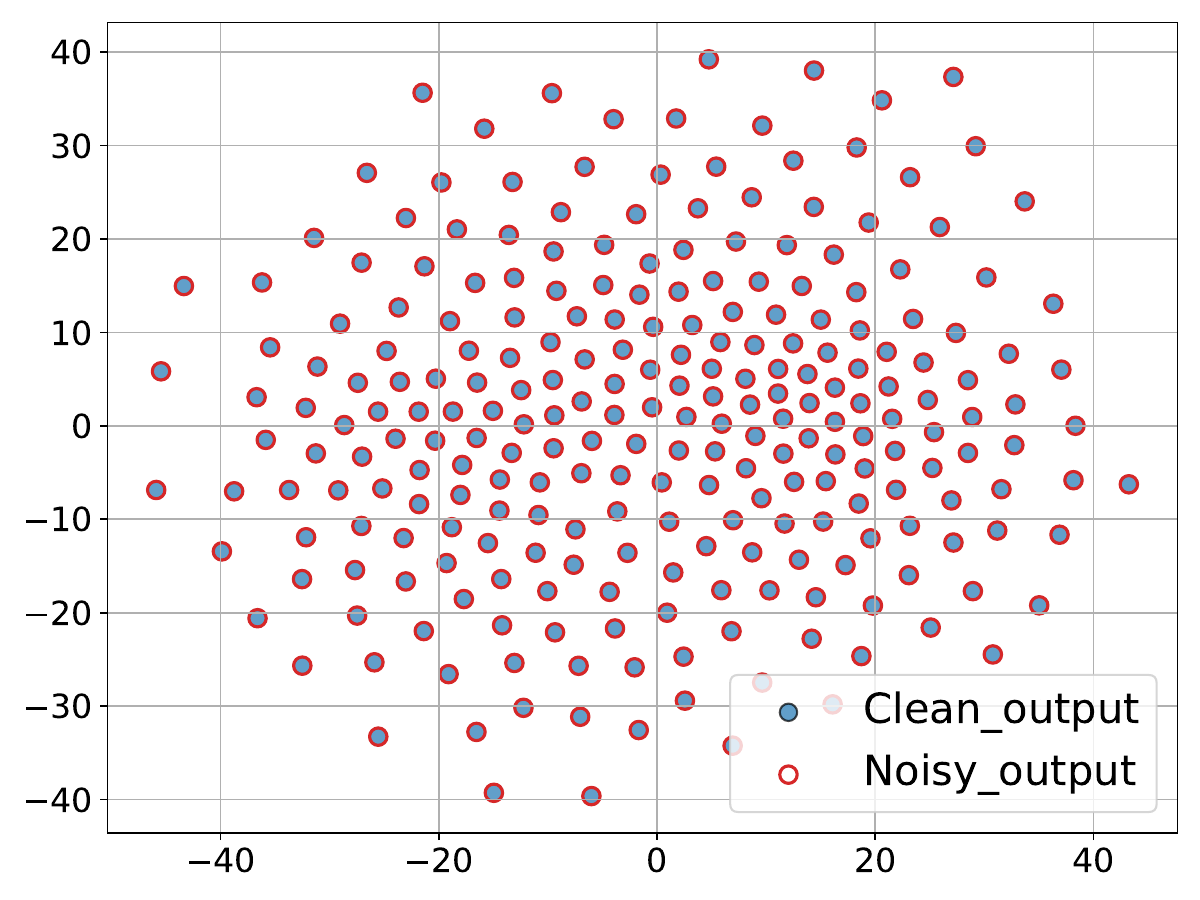}%
            \includegraphics[height=2.4cm]{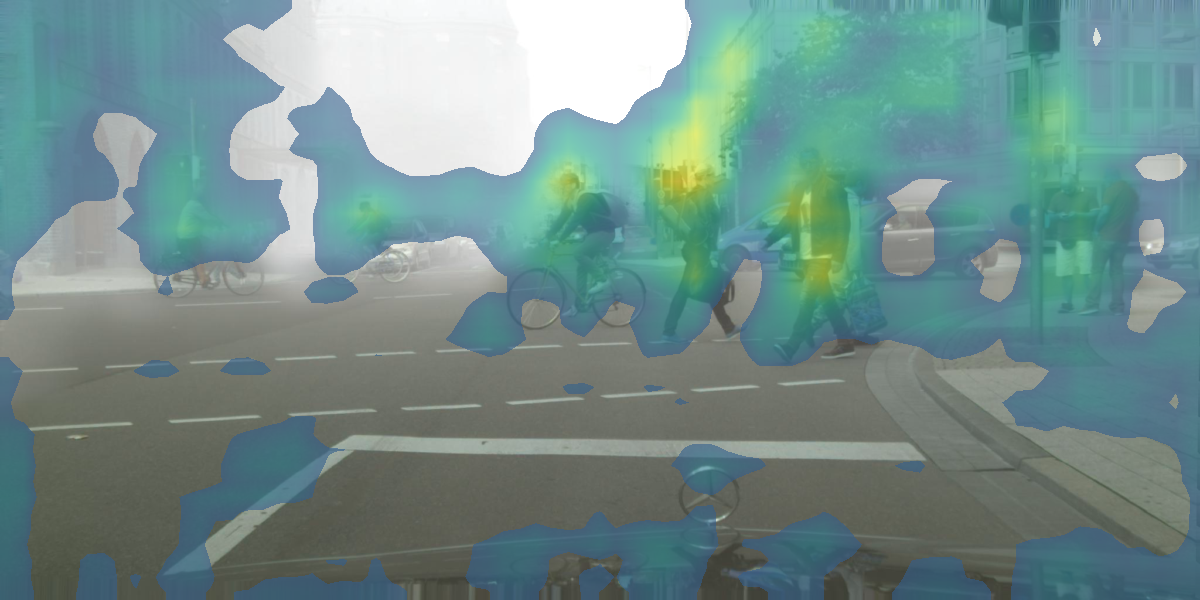}%
        \end{minipage}%
        \label{fig:vis_capture_hi}
    }
    \caption{\textbf{Layer Response and Feature Activation.} Images on the left show how the layer responds to clean and noise-injected inputs. We use t-SNE to project the layer’s output features for both types of inputs, allowing us to visualize how the layer responds under perturbations. Points that are closer together indicate higher similarity. The images on the right highlight regions of the input image with high feature activations, obtained by projecting the feature map back onto the original image and blending it with the input images. More images are shown in supplementary material.}
    \label{fig:vis_capture}
\end{figure}

\label{sec:intro}
\begin{figure}
    \centering
    \includegraphics[width=1.0\linewidth]{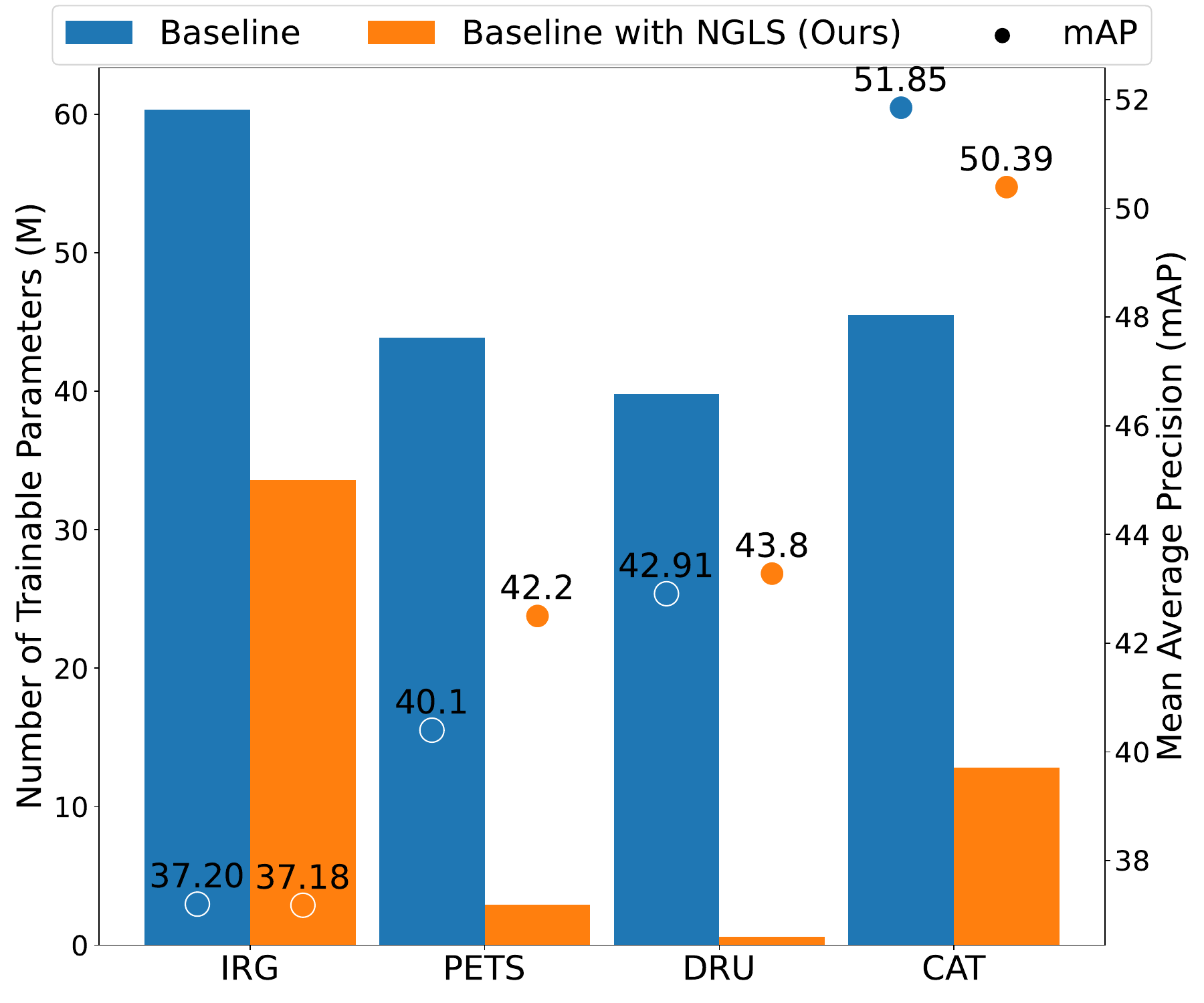}
    \caption{\textbf{Effectiveness of Noise-Guided Layer Selection.} Integrating NGLS into different DAOD methods substantially reduces the number of trainable parameters during adaptation, while maintaining or even improving performance.}
    \label{fig:teaser}
\end{figure}

Object detection models often experience significant performance drops when deployed across domains due to the distribution gap between source training data and target testing data. For example, a model pre-trained on clear-weather images may struggle to accurately localize and classify objects under adverse weather conditions such as fog or heavy rain. To address this problem, Domain Adaptive Object Detection (DAOD), including Source-Free Object Detection (SFOD) and Unsupervised Domain Adaptive Object Detection (UDAOD), remains an active and important area of research. Although existing SFOD~\cite{vs2023instance, liu2023periodically, khanh2024dynamic, li2022source} and UDAOD~\cite{cao2023contrastive, li2022cross, kennerley2024cat, huang2024blenda} methods successfully adapt detectors from a source to a target domain, they typically fine-tune the entire model. This requires updating a large number of parameters, leading to low parameter efficiency and high GPU memory consumption. Moreover, maintaining a separate fully fine-tuned model for each target domain increases a storage cost that grows linearly with the number of domains, making it impractical for real-world scenarios with diverse or dynamic domains. Therefore, developing parameter-efficient DAOD methods has become an urgent and practical necessity.

To achieve parameter-efficient DAOD, a naive approach would be to broadly or randomly select a subset of layers for fine-tuning. However, such an unguided selection often leads to redundant parameter updates and limited gains in efficiency. Because these layers are not chosen based on their explicit relevance to adaptation, this approach can introduce unnecessary computational overhead and prevent the model from fully leveraging parameter-efficient learning. Moreover, random or heuristic selection offers little explainability, making it difficult to analyze which model components truly drive adaptation. To address this, we propose a systematic, layer-selection strategy that targets a carefully chosen subset of layers.

To avoid an expensive brute-force layer search, we propose Noise-Guided Layer Selection (NGLS) for parameter-efficient DAOD. We find that the similarity between the clean and the noise-injected features of each layer can effectively reveal the extent of feature stability under domain shift. As illustrated in Figure~\ref{fig:vis_capture}, layers that respond differently to latent perturbations (low similarity) tend to process unstable global context. In contrast, layers with consistent responses predominantly capture invariant semantic structures associated with target categories. Because these category-level semantic and structural patterns are far more coherent across domains than global features, adapting these resilient layers enables both parameter efficiency and effective domain alignment. Finally, we select the layers exhibiting high similarity for parameter-efficient adaptation. In Figure~\ref{fig:teaser}, it shows NGLS can effectively reduce the number of trainable parameters without adding extra layers to the backbone, while maintaining or even improving the performance of baseline DAOD methods. In addition, NGLS is a plug-and-play layer selection method that can be easily integrated into other existing DAOD frameworks.
 
Notably, our method requires only a small number of images from an auxiliary dataset independent of both the source and target domains, yet effectively identifies the layers most critical for adaptation. By fine-tuning only these selected layers, NGLS achieves performance comparable to full-model fine-tuning while reducing trainable parameters and GPU memory usage. To demonstrate its effectiveness and generality, we integrate NGLS into several state-of-the-art DAOD methods across two settings, SFOD and UDAOD, using different detectors, including Faster R-CNN and Deformable DETR.

\noindent Our main contributions are summarized below:
\begin{itemize}
    \item \textcolor{black}{We propose NGLS, a simple yet principled plug-and-play layer selection strategy that uses Gaussian noise perturbation as a diagnostic probe to identify backbone layers most critical to domain shifts.}

    \item \textcolor{black}{By fine-tuning only the NGLS-selected layers, our approach substantially reduces trainable parameters and GPU memory consumption during training while introducing zero inference overhead, achieving competitive or superior performance to full-model fine-tuning in both SFOD and UDAOD settings.}

    \item \textcolor{black}{NGLS requires only a handful of auxiliary images for layer selection, eliminating the need to access full source or target domain datasets, thereby enabling practical, privacy-preserving, and data-efficient adaptation.}
\end{itemize}

%% file: sec/2_related.tex
\begin{figure*}[ht]
    \centering
    \includegraphics[width=1.0\linewidth]{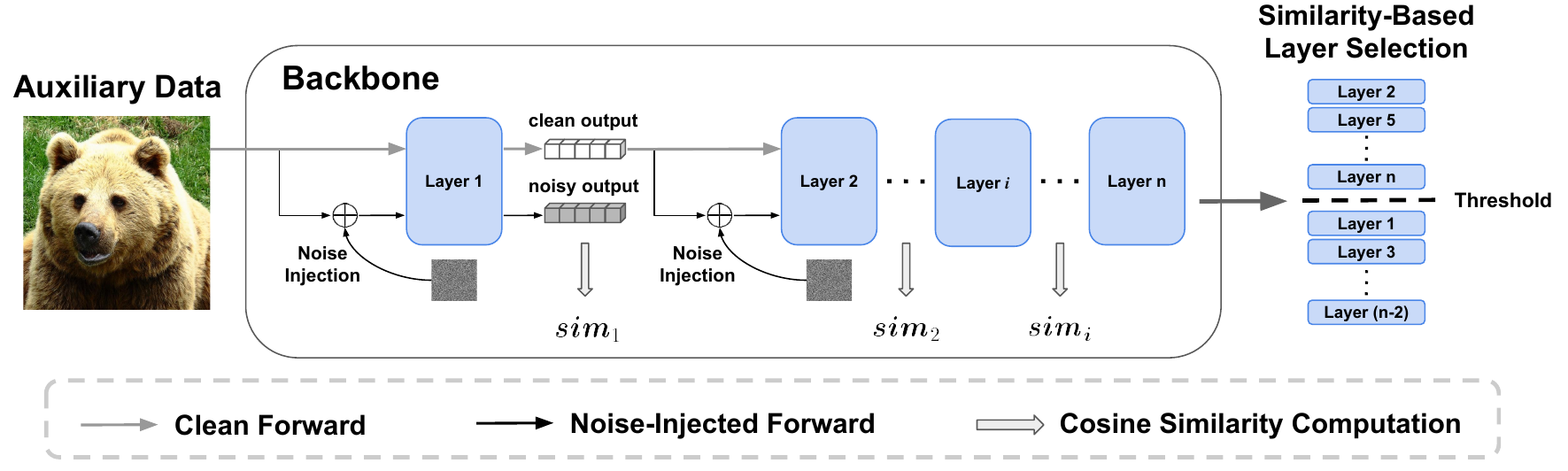}
    \caption{\textbf{Overview.} We provide an overview of \textbf{NGLS} here. \textit{Clean Forward} denotes passing clean features into the layer without noise injection, while \textit{Noise-Injected Forward} denotes injecting Gaussian noise into the clean features before feeding them into the layer. For each layer, we obtain outputs corresponding to both clean and noise-injected inputs and compute the cosine similarity between them. Specifically, $sim_1 = cos(\text{clean\_output\_1, noisy\_output\_1})$ is the similarity between the clean and noisy outputs of layer 1, $sim_2 = cos(\text{clean\_output\_2, noisy\_output\_2})$ is the similarity between the clean and noisy outputs of layer 2, and so on. After computing the similarity for all backbone layers, we select layers with high similarity for adaptation.}
    \label{fig:overview}
\end{figure*}

\section{Related Works}
\label{sec:related_works}

\subsection{Identifying Key Parameters for Adaptation}
Recent studies~\cite{meng2022locating, zhang2024overcoming} have focused on identifying task-relevant parameters in foundation models, updating only a small subset of parameters to retain the capabilities of the original model while enabling continual learning. \textcolor{black}{In few-shot classification, Shen~\etal~\cite{shen2021partial} show that partial fine-tuning can outperform full fine-tuning by mitigating overfitting. By empirically evaluating manually partitioned layer groups, they show that selectively updating specific blocks preserves generic representations while adapting to novel tasks.} Meng~\etal~\cite{meng2022locating} introduce Gaussian noise to investigate how autoregressive transformer language models store and retrieve factual knowledge. Building on this, Zhang~\etal~\cite{zhang2024overcoming} analyze the contributions of individual MLP layers within transformer blocks to output predictions, proposing a sparse update strategy that targets only the most relevant parameters. In the context of domain adaptation, some studies also explore parameters or modules that are most influential for adaptation. In Domain-Invariant Parameter Exploring (DIPE)~\cite{wang2022exploring}, the authors provide an important insight: \textit{rather than attempting to learn domain-invariant representations, it is more effective to explore the domain-invariant parameters of the model.} To this end, they design a domain-balanced identifying criterion that examines whether parameters play consistent positive or negative roles in the same positions across the source and target models during forward propagation. To further enhance model performance during Test-Time Adaptation (TTA), Yu~\etal~\cite{yu2024domain} propose DPLOT to identify specific blocks in a pre-trained network by comparing prototype features before and after adapting each block with noisy images. Specifically, DPLOT identifies domain-specific blocks and adapts them through entropy minimization on unlabeled target data, followed by paired-view pseudo-label generation. However, both DIPE and DPLOT primarily aim to enhance model performance in the target domain, rather than reducing the number of trainable parameters or GPU memory consumption, which are critical for practical deployment on resource-constrained scenarios.

\subsection{Model Adaptation}
Some studies explore parameter-efficient fine-tuning by inserting small trainable modules, adapters, into pretrained models. Early methods~\cite{houlsby2019parameter, rebuffi2017learning} introduce bottleneck layers into each block, enabling efficient transfer across multiple tasks. LoRA~\cite{hu2022lora} further reduces parameter cost by learning low-rank updates to weight matrices, while AdaptFormer~\cite{chen2022adaptformer} extends this idea to vision transformers and demonstrates strong performance in image classification. However, these approaches do not address the problem of how to selectively identify which layers should be adapted, and thus typically insert the adapter to the whole backbone.

\begin{figure*}[ht]
    \centering
    \captionsetup[subfigure]{justification=centering, margin={0.5cm, 0cm}}
    \subcaptionbox{FRCNN (VGG16)}[0.33\textwidth]{
    \includegraphics[width=\linewidth]{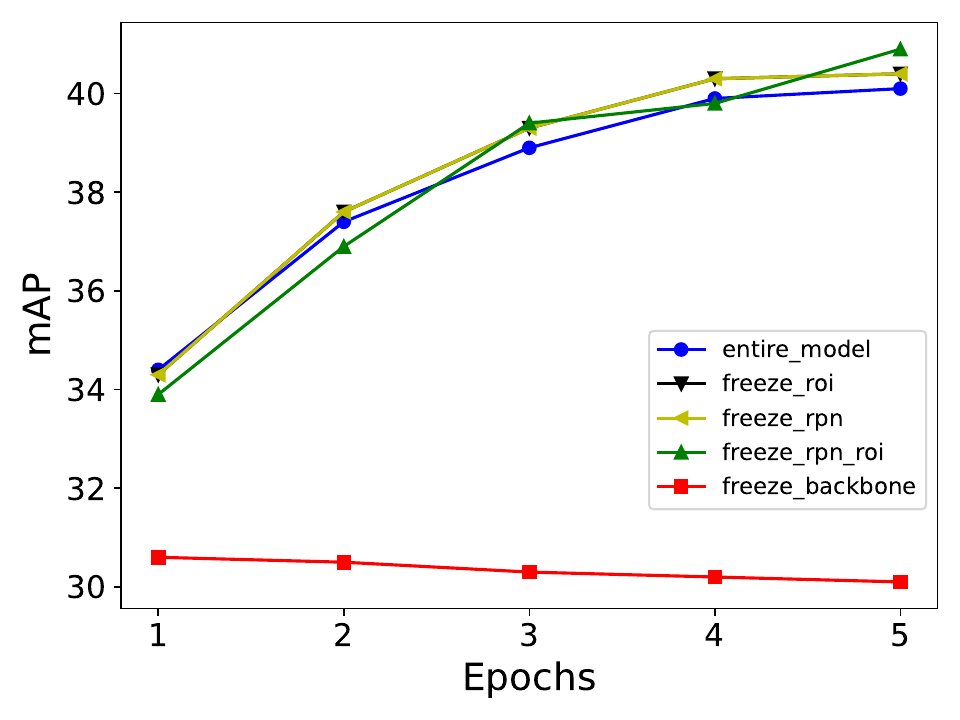}
    }
    \subcaptionbox{FRCNN (ResNet50)}[0.33\textwidth]{
    \includegraphics[width=\linewidth]{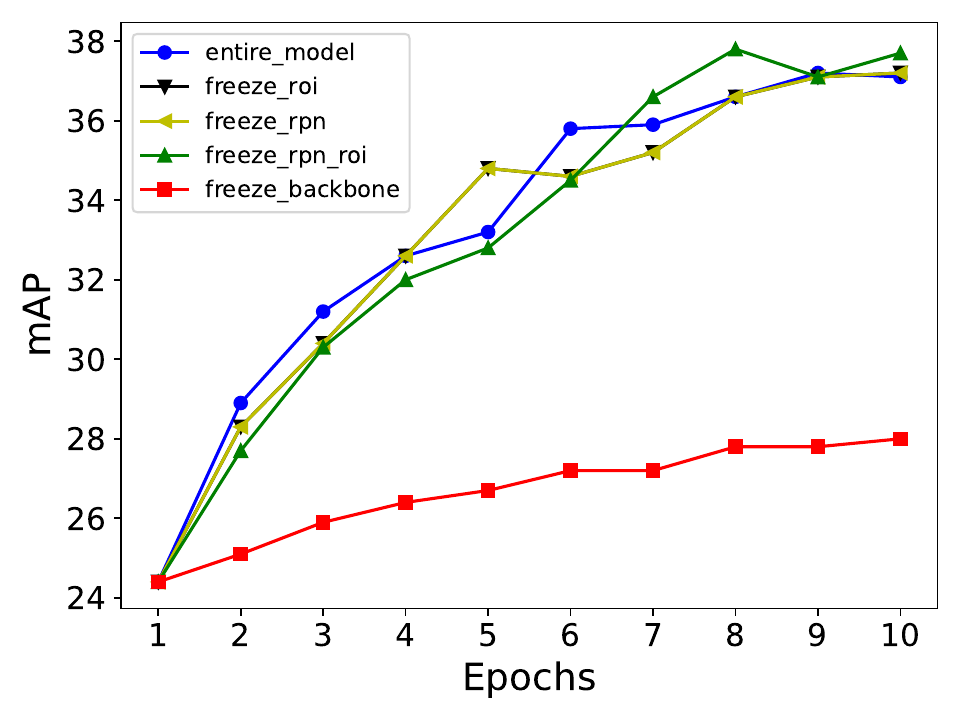}
    }
    \subcaptionbox{DeDETR (ResNet50)}[0.33\textwidth]{
    \includegraphics[width=\linewidth]{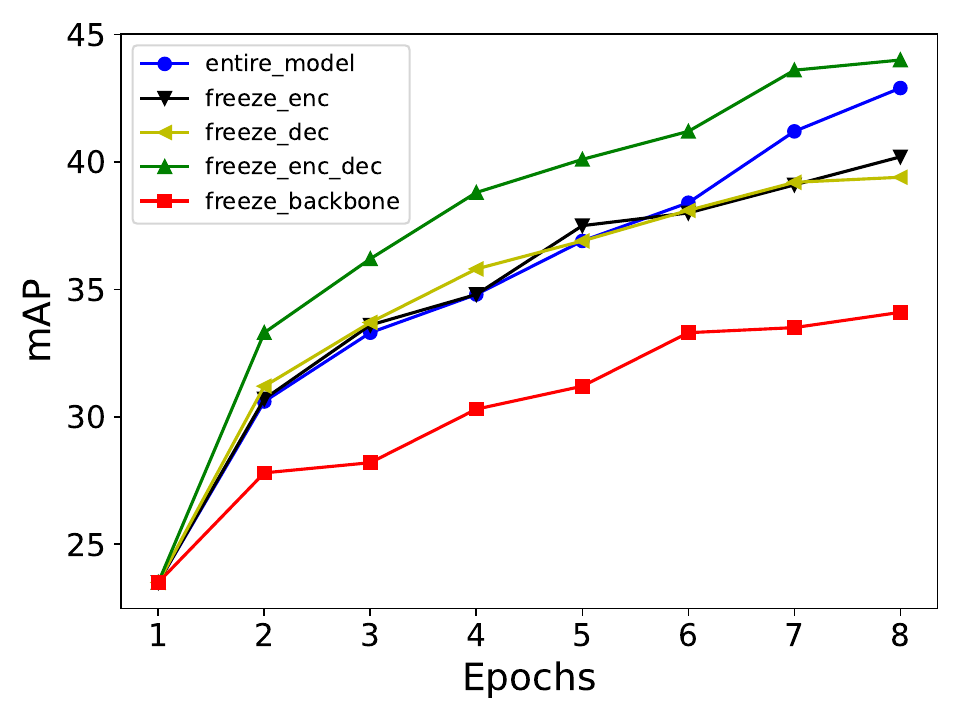}
    }
    \caption{\textbf{Detector Modules Analysis.} The results demonstrate that across different backbones (VGG16 and ResNet-50) and detectors (Faster R-CNN and Deformable DETR), the lowest performance occurs when the backbone is frozen during adaptation. This experiment is conducted on the Cityscapes to Foggy Cityscapes adaptation.}
    \label{fig:backbone_role}
\end{figure*}

\subsection{Domain Adaptive Object Detection}
Since collecting labeled data is challenging, many DAOD methods leverage unlabeled data to improve model performance, such as Source-Free Object Detection (SFOD) and Unsupervised Domain Adaptive Object Detection (UDAOD). The key difference between SFOD and UDAOD lies in whether labeled source data is used during fine-tuning. Existing SFOD~\cite{chu2023adversarial, li2021free, vs2023instance, liu2023periodically, khanh2024dynamic, li2022source} and UDAOD~\cite{cao2023contrastive, li2022cross, kennerley2024cat, huang2024blenda} methods commonly employ Faster R-CNN (FRCNN)~\cite{ren2015faster} or Deformable DETR (DeDETR)~\cite{zhu2020deformable} as the base detector and adopt the Mean Teacher (MT)~\cite{tarvainen2017mean} framework as the training paradigm (the student model is guided by the teacher model, and the teacher model is updated via exponential moving average). Among these methods, the Instance Relation Graph (IRG)~\cite{vs2023instance} and Periodically Exchange Teacher-Student (PETS)~\cite{liu2023periodically} are state-of-the-art (SOTA) SFOD approaches that employ different backbones in FRCNN. Specifically, VS~\etal~\cite{vs2023instance} introduce the IRG network and a graph convolution network to enhance target domain representation, improving pseudo-label quality and boosting adaptation performance. Liu~\etal~\cite{liu2023periodically} propose PETS, which employs two teacher models to stabilize training, ensuring more reliable adaptation and improving adaptation results. Khanh~\etal~\cite{khanh2024dynamic} propose Dynamic Retraining-Updating (DRU) to address degradation in the mean teacher framework and is the first study to investigate the effectiveness of DeDETR for SFOD. Their approach achieves SOTA performance compared to prior SFOD methods. 

In UDAOD, labeled source data and unlabeled target data are available during the fine-tuning (adaptation) stage; several methods~\cite{cao2023contrastive, kennerley2024cat, huang2024blenda} mitigate domain discrepancies by aligning image features across source and target domains through adversarial training. To further improve pseudo-label quality, Kennerley~\etal~\cite{kennerley2024cat} propose Class-Aware Teacher (CAT) to reduce the class bias within the model, and achieve SOTA performance in UDAOD task. 

Although these methods effectively reduce the domain gap between the source and target domain, they typically do so by fine-tuning the entire source-pretrained model on the target domain, which requires updating a large number of parameters. Compared to these methods, NGLS significantly reduces the number of trainable parameters while achieving competitive or even better performance.

%% file: sec/3_method.tex
\begin{figure*}[ht]
    \centering
    \begin{minipage}{0.48\textwidth}
        \centering
        \textbf{Layers that focus on whole image}\\[0.5em]
        \includegraphics[width=0.48\linewidth]{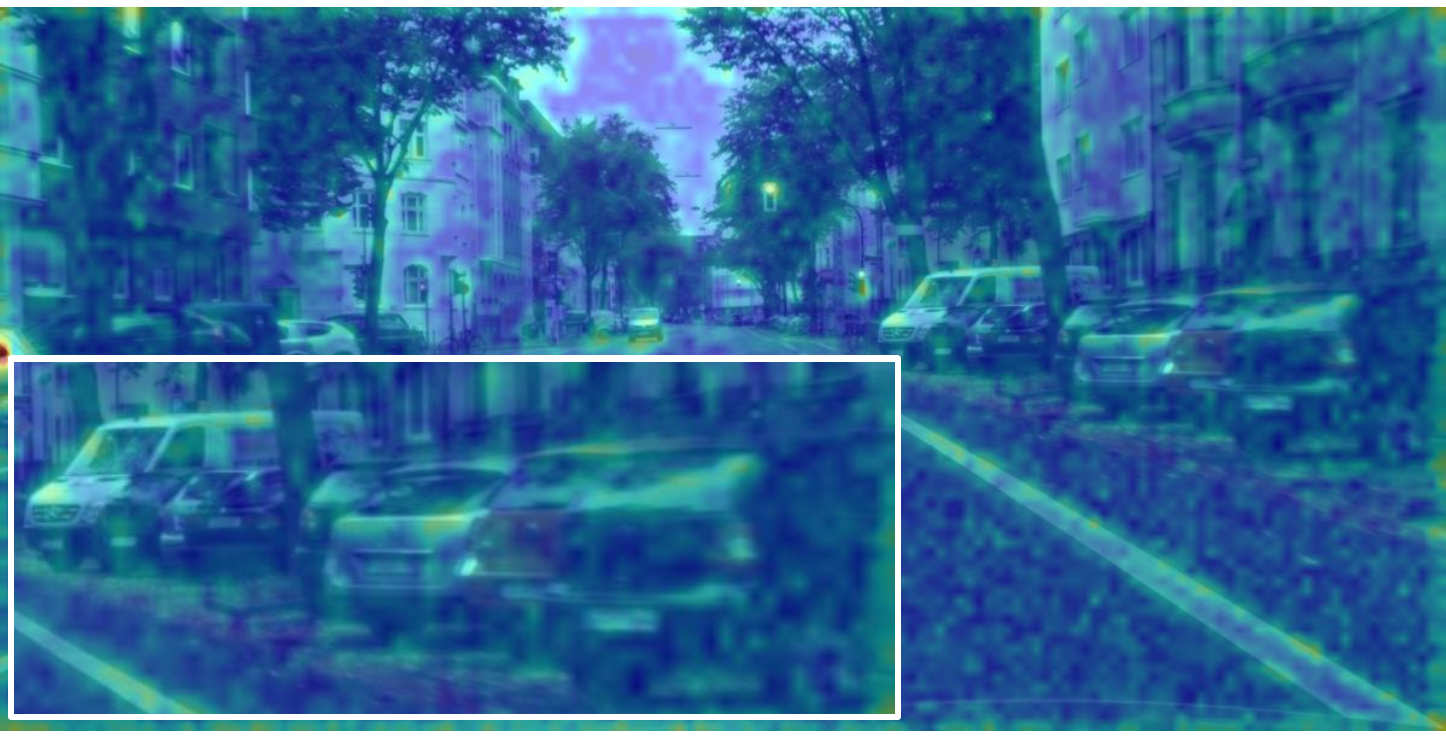}
        \hfill
        \includegraphics[width=0.48\linewidth]{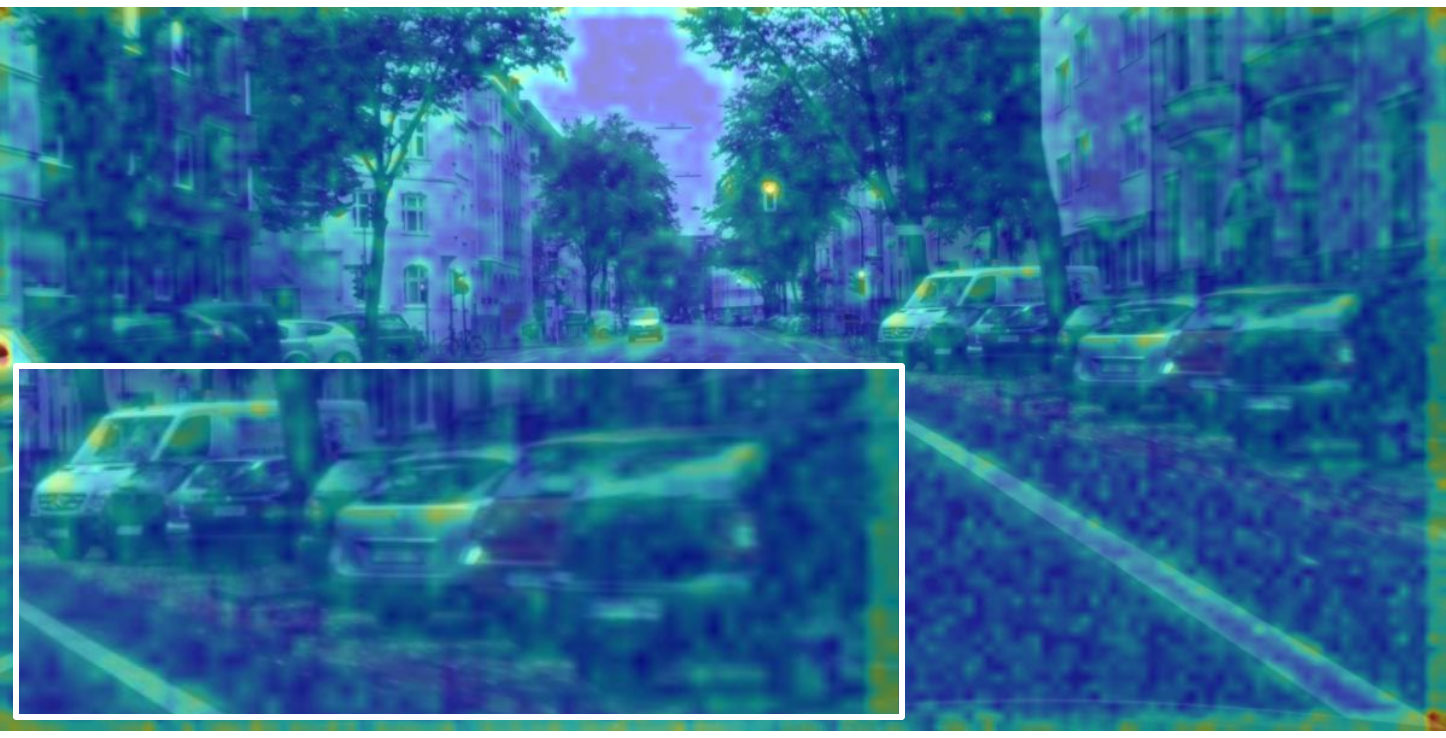}
    \end{minipage}
    \hfill
    \begin{minipage}{0.48\textwidth}
        \centering
        \textbf{Layers that focus on important information}\\[0.5em]
        \includegraphics[width=0.48\linewidth]{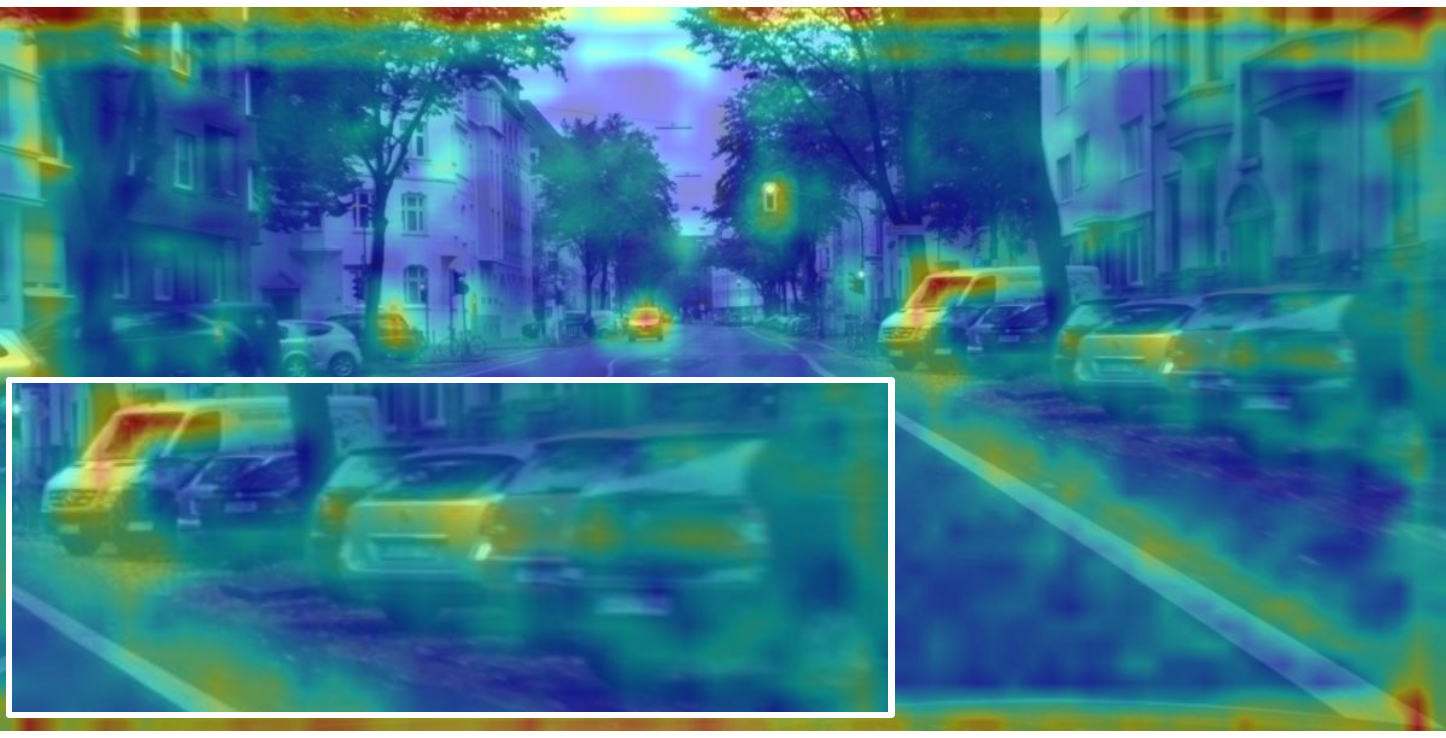}
        \hfill
        \includegraphics[width=0.48\linewidth]{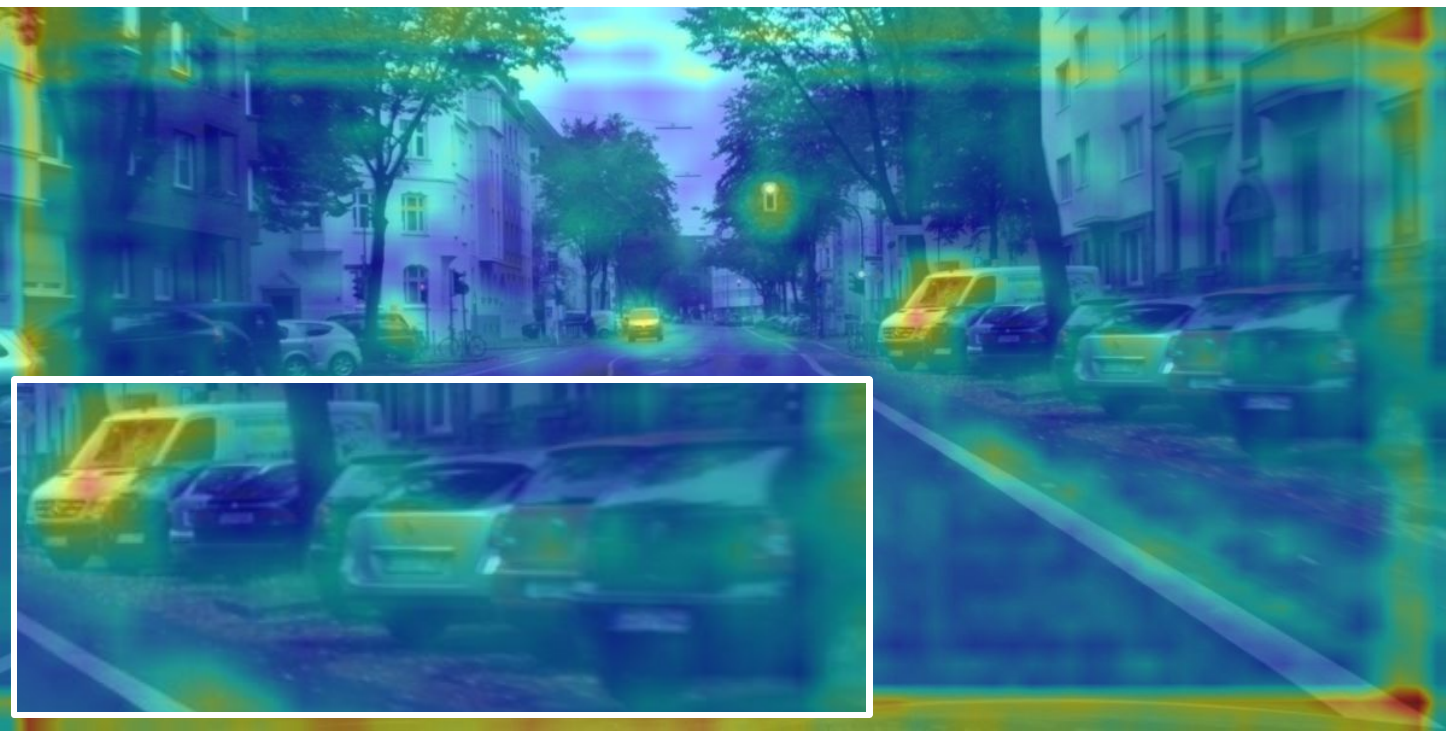}
    \end{minipage}
    \caption{\textbf{Heatmap Visualization.} We apply RGB-space noise to the input image and feed it into the source model to examine how different backbone layers respond to the induced distortion. We observe that some backbone layers produce activations across the entire image, whereas others continue to focus on semantically important regions, although with weaker responses than when processing images from the source domain. This observation suggests that certain layers retain useful semantic representations despite the distortion, motivating us to enhance their feature extraction capability during adaptation so that they can preserve discriminative semantic information under distribution shifts.}
    \label{fig:heatmap}
\end{figure*}

\section{Method}
\label{sec:method}
In this section, we present Noise-Guided Layer Selection (NGLS), a fine-tuning approach that updates only specific backbone layers in an object detection model. In Section~\ref{sec:3_1}, we discuss the pivotal role of the backbone in Domain Adaptive Object Detection (DAOD), which helps explain why we apply NGLS to the backbone rather than other detector modules. In Section~\ref{sec:3_2}, we detail how NGLS selects specific backbone layers for adaptation. The overview of NGLS is illustrated in Figure~\ref{fig:overview}.

\subsection{Why Apply NGLS to Backbone?}
\label{sec:3_1}
Several studies~\cite{chen2019detnas, gao2019res2net, liu2020cbnet} have highlighted the critical role of the backbone in many computer vision tasks, including object detection and image classification. The performance of these tasks largely depends on the quality of features extracted by the backbone. 

To demonstrate that the backbone plays a crucial role in DAOD, we conduct a simple experiment using our baseline DAOD methods. Specifically, we freeze different modules of the detector to observe which component has the greatest influence on model performance during adaptation. For example, in Periodically Exchange Teacher-Student (PETS)~\cite{liu2023periodically}, the base model is Faster R-CNN (FRCNN), which consists of a backbone, a region proposal network (RPN), and a region of interest (ROI) head. We freeze each module of Faster R-CNN in turn and follow the PETS adaptation pipeline to adapt the model from source to target domain. We perform four experiments: freezing the backbone, freezing the RPN, freezing the ROI head, freezing both the RPN and ROI head, and evaluate which setting leads to the most significant performance degradation in the target domain. As an example, we consider the case where the backbone is frozen, which can be formulated as:
\begin{equation}
\theta_{\mathrm{trainable}}
\leftarrow
\theta_{\mathrm{trainable}}
-\eta\nabla_{\theta_{\mathrm{trainable}}}
\mathcal L_{\mathrm{detection}},
\end{equation}
where $\theta_{\mathrm{trainable}}=\{\theta_{\mathrm{rpn}},\theta_{\mathrm{roi}}\}$. The same analysis is applied to Dynamic Retraining-Updating (DRU)~\cite{khanh2024dynamic}, which uses Deformable DETR (DeDETR) as its base model. Similar to FRCNN, DeDETR can be divided into three modules, the backbone, the encoder, the decoder, and we apply the same procedure as used for FRCNN. As shown in Figure~\ref{fig:backbone_role}, we conduct experiments on the Cityscapes to Foggy Cityscapes adaptation task, where the goal is to adapt a model trained on the source domain (Cityscapes) to the target domain (Foggy Cityscapes). We observe that freezing the backbone leads to a substantial performance drop in the target domain, while freezing other modules results in only minor differences compared to full-model fine-tuning. This observation indicates that the backbone plays the most critical role in adapting the model to a new, unseen domain.

\subsection{Noise-Guided Layer Selection}
\label{sec:3_2}
Different backbone layers exhibit varying degrees of sensitivity to feature perturbations. Some layers are highly affected by changes in their input representations, whereas others maintain relatively consistent outputs. We hypothesize that layers exhibiting greater representation stability are promising candidates for parameter-efficient domain adaptation, as they may preserve reusable task-relevant information even when input features are perturbed, as shown in Figure~\ref{fig:heatmap}. To identify such layers, we introduce Gaussian noise into intermediate feature representations and measure the similarity between the clean and perturbed layer outputs.

As illustrated in Figure~\ref{fig:overview}, we inject noise into the clean input at each layer, where the clean input is the clean output of the previous layer, to generate the noise-injected input. Both the clean and noise-injected inputs are then passed through the next layer to produce corresponding outputs, and we compute their cosine similarity to evaluate whether the layer remains stable under domain shift. For example, at layer $f^{[i]}$, we inject Gaussian noise into the clean output of layer $f^{[i-1]}$ and feed both the clean output $v^{clean}_{i-1}$ and the noise-injected one, $(v^{clean}_{i-1}+\epsilon)$, into layer $f^{[i]}$. We then compute the cosine similarity between the noisy and clean outputs at layer $f^{[i]}$ to evaluate whether the layer produces consistent features under domain shifts. This process is repeated for each subsequent layer to obtain similarity scores across the backbone, and the process can be formulated as:
\begin{equation}
    v_i^{clean} = f^{[i]}(v^{clean}_{i-1}),
\end{equation}
\begin{equation}
    v_i^{noisy} = f^{[i]}(v^{clean}_{i-1} + \epsilon), \text{where}~~ \epsilon \sim \mathcal{N}(m, \sigma^2),
\end{equation}
\begin{equation}
    sim_i = cos(v_i^{clean}, v_i^{noisy}),
\end{equation}
where $sim_i$ is the cosine similarity between outputs from $i^{th}$ backbone layer $f^{[i]}$. 

After obtaining similarity scores for each layer $\{sim_1, ..., sim_{i}, ..., sim_n\}$, we select layers with the similarity surpassing a specific threshold and fine-tune only these layers for the target domain. Algorithm~\ref{alg:code_ngls} shows the pseudocode for NGLS. 
\begin{algorithm}[t]
\caption{Noise-Guided Layer Selection (NGLS)}
\label{alg:code_ngls}
\begin{algorithmic}[1]
\Require Auxiliary dataset $D$; Threshold $\gamma$; Backbone layers $F = \{f^{[1]}, f^{[2]}, \ldots, f^{[n]}\}$
\Ensure Selected layer list $L$

\State Initialize similarity scores:
\State $\texttt{Dict}[i] \gets 0$ for $i = 1, \ldots, n$

\For{each image $x \in D$}
    \State $v_{\mathrm{clean}}^0 \gets \texttt{preprocess}(x)$
    \For{$i = 1, \ldots, n$}
        \State $\epsilon_i \sim \mathcal{N}(m, \sigma^2)$
        \State $v_{\mathrm{noisy}}^i \gets f^{[i]}(v_{\mathrm{clean}}^{i-1} + \epsilon_i)$
        \State $v_{\mathrm{clean}}^i \gets f^{[i]}(v_{\mathrm{clean}}^{i-1})$
        \State $\mathrm{sim}_i \gets \cos(v_{\mathrm{clean}}^i, v_{\mathrm{noisy}}^i)$
        \State $\texttt{Dict}[i] \gets \texttt{Dict}[i] + \mathrm{sim}_i$
    \EndFor
\EndFor

\State Initialize selected layer list:
\State $L \gets [\,]$

\For{$i = 1, \ldots, n$}
    \State $\texttt{Dict}[i] \gets \dfrac{\texttt{Dict}[i]}{|D|}$
    \If{$\texttt{Dict}[i] > \gamma$}
        \State Append $f^{[i]}$ to $L$
    \EndIf
\EndFor

\State \Return $L$
\end{algorithmic}
\end{algorithm}

%% file: sec/4_experiments.tex
\section{Experiments}

\begin{table*}[h]
    \caption{\textbf{Cityscapes to Different Weather Conditions.} We present the performance of baseline methods alongside the results obtained after integrating our approach. * indicates performance reproduced using the officially released code. ``FRCNN'' refers to Faster R-CNN, and ``DeDETR'' refers to Deformable DETR. ``Trainable Params'' indicates trainable parameters during adaptation, and ``Peak Memory Reserved'' indicates the maximum GPU memory usage during adaptation. The best performance is highlighted in \textbf{bold} for each method.}
    \centering
    \resizebox{0.95\textwidth}{!}{
    \begin{tabular}{c|c|c|c|ccc}
    \toprule
    & \multirow{2}{*}{Methods} & \multirow{2}{*}{Bench.} & Detector & Trainable & Peak Memory & \multirow{2}{*}{mAP} \\
    &&& (Backbone) & Params (M) $\downarrow$ & Reserved (MB) $\downarrow$& \\
    \hline
    \hline
    \multirow{3}{*}{UDAOD} & CAT & & \multirow{3}{*}{FRCNN} & 45.5 & 22,108 & \textbf{52.5} \\
    & CAT$^*$ (Baseline) & C2F & & 45.5  & 22,108  & 51.8 \\
    & CAT$^*$ + NGLS & & & \textbf{12.8 (-71.8\%)} & \textbf{21,122 (-4.45\%)} & 50.4 \\
    \hline
    \hline
    \multirow{12}{*}{SFOD} & DRU & \multirow{9}{*}{C2F} & \multirow{3}{*}{DeDETR} & 39.8 & 20,366 & 43.6 \\
    & DRU$^*$ (Baseline) & & & 39.8 & 20,366 & 42.9 \\
    & DRU$^*$ + NGLS & & & \textbf{0.8 (-97.9\%)} & \textbf{16,170 (-20.6\%)} & \textbf{43.8} \\
    \cline{2-2}
    \cline{4-7}
    & IRG & & \multirow{3}{*}{FRCNN} & 60.3 & 6,126  & 37.1 \\
    & IRG$^*$ (Baseline) & & & 60.3  & 6,126  & \textbf{37.2} \\
    & IRG$^*$ + NGLS & & & \textbf{33.5 (-44.4\%)} & \textbf{5,392 (-11.9\%)} & 37.2 \\
    \cline{2-2}
    \cline{4-7}
    & PETS & & \multirow{3}{*}{FRCNN} & 43.8 & 16,146 & 40.3 \\
    & PETS$^*$ (Baseline) & & & 43.8  & 16,146 & 40.1 \\
    & PETS$^*$ + NGLS & & & \textbf{2.9 (-93.3\%)} & \textbf{15,648 (-3\%)} & \textbf{42.2} \\
    \cline{2-7}
    & IRG & & \multirow{3}{*}{FRCNN} & 60.3 & 6,478 & 19.3 \\
    & IRG$^*$ (Baseline) & C2R & & 60.3 & 6,478 & 19.3 \\
    & IRG$^*$ + NGLS & & & \textbf{33.5 (-44.4\%)} & \textbf{5,314 (-17.9\%)} & \textbf{19.5} \\
    \bottomrule
    \end{tabular}
    }
    \label{tab:city_2_weather}
\end{table*}

\begin{table*}[h]
    \caption{\textbf{Sim10k to Cityscapes Car.} Results of adaptation from synthetic (Sim10K) to real (Cityscapes Car) scenes. * : reproduced using official code. \textbf{Bold}: the best performance.}
    \centering
    \resizebox{0.95\textwidth}{!}{
    \begin{tabular}{c|c|c|c|ccc}
    \toprule
    & \multirow{2}{*}{Methods} & \multirow{2}{*}{Bench.} & Detector & Trainable & Peak Memory & \multirow{2}{*}{mAP} \\
    &&& (Backbone) & Params (M) $\downarrow$ & Reserved (MB) $\downarrow$& \\
    \hline
    \hline
    \multirow{9}{*}{SFOD} & DRU & \multirow{9}{*}{S2C} & \multirow{3}{*}{DeDETR} & 39.8 & 20,358 & \textbf{58.7} \\
    & DRU$^*$ (Baseline) & & & 39.8 & 20,358 & \textbf{58.7} \\
    & DRU$^*$ + NGLS & & & \textbf{2.9 (-92.7\%)} & \textbf{16,168 (-20.5\%)} & 57.2 \\
    \cline{2-2}
    \cline{4-7}
    & IRG & & \multirow{3}{*}{FRCNN} & 60.3 & 6,126 & 45.2 \\
    & IRG$^*$ (Baseline) & & & 60.3 & 6,126 & 46 \\
    & IRG$^*$ + NGLS & & & \textbf{33.4 (-44.4\%)} & \textbf{5,390 (-12\%)} & \textbf{47.3} \\
    \cline{2-2}
    \cline{4-7}
    & PETS & & \multirow{3}{*}{FRCNN} & 43.8 & 8,554 & 57.8 \\
    & PETS$^*$ (Baseline) & & & 43.8 & 8,554 & \textbf{57.9} \\
    & PETS$^*$ + NGLS & & & \textbf{9.9 (-77.4\%)} & \textbf{8,172 (-4.4\%)} & 56 \\
    \bottomrule
    \end{tabular}
    }
    \label{tab:sim_2_city}
\end{table*}

\textbf{Datasets and Evaluation.} To demonstrate the effectiveness of NGLS, we evaluate it across various domain shifts, including (1) Cityscapes to Foggy Cityscapes (C2F), (2) Sim10k to Cityscapes Car (S2C), (3) PASCAL VOC to Clipart (P2C), (4) PASCAL VOC to Watercolor (P2W), (5) Cityscapes to Dusk Rainy (C2R), and (6) VisDrone to UAVDT (V2U). \textbf{Cityscapes}~\cite{cordts2016cityscapes} is a real urban scene dataset with 2,975 training images and 500 validation images, containing eight classes: person, rider, car, train, bicycle, motorbike, truck, and bus. \textbf{Foggy Cityscapes}~\cite{sakaridis2018semantic} is a synthetic dataset derived from Cityscapes, simulating three fog levels (0.02, 0.01, and 0.005) to represent varying visibility conditions. \textbf{Sim10k}~\cite{johnson2016driving} is a synthetic dataset rendered from the video game Grand Theft Auto V (GTA V), containing 10,000 images of cars. \textbf{Cityscapes Car} retains only car images from the Cityscapes dataset, discarding all other categories. \textbf{PASCAL VOC}~\cite{everingham2010pascal} contains 20 categories of common objects from real world with bounding box and class annotations. \textbf{Clipart1k}~\cite{inoue2018cross} contains clipart images and shares the same 20 classes with PASCAL VOC dataset. \textbf{Watercolor2k}~\cite{inoue2018cross} contains watercolor style images, which consists of images from 6 classes and shares with the same classes in PASCAL VOC dataset. \textbf{Dusk Rainy}~\cite{wu2021vector} contains 3,501 rainy images selected from the BDD100k dataset~\cite{yu1805bdd100k}. VisDrone~\cite{zhu2021detection} consists of 7,019 high-resolution aerial images with 10 categories. Following previous study~\cite{du2023adaptive}, we use 6,471 images for training and 548 images for evaluation. UAVDT~\cite{Uavdt} contains 23,258 training images and 15,069 testing images, containing 3 classes that shares with the same classes in VisDrone. Following prior works, we report AP50 as the mean average precision (mAP) to evaluate detection performance.

We evaluate NGLS by integrating it into four state-of-the-art DAOD methods: Instance Relation Graph (IRG)~\cite{vs2023instance}, Periodically Exchange Teacher–Student (PETS)~\cite{liu2023periodically}, Dynamic Retraining–Updating (DRU)~\cite{khanh2024dynamic}, and Class-Aware Teacher (CAT)~\cite{kennerley2024cat}. We further apply NGLS to context-enhanced adaptive sparse convolutional network (CEASC)~\cite{du2023adaptive}, a baseline method for object detection in drone images.

\subsection{Implementation Details}
Following the baseline implementations, we use PyTorch with Detectron2 for the DAOD methods and PyTorch with MMDetection for CEASC. We employ the COCO dataset as auxiliary data, as it does not overlap with any adaptation benchmarks. All hyperparameters during fine-tuning follow the original settings of the respective baseline methods. For a fair comparison, all baselines are reproduced using their officially released code without modification, and our approach is applied using the same hyperparameters. All experiments are conducted on a single NVIDIA GeForce RTX 3090 GPU, except for CAT, which requires four GPUs.

\subsection{Comparison with Baseline Methods}

\textbf{Adverse Weather Adaptation.} Table~\ref{tab:city_2_weather} presents the evaluation results of the detector pre-trained on Cityscapes and adapted to Foggy Cityscapes or Dusk Rainy. The results show that integrating our method significantly reduces the number of trainable parameters and peak memory reserved in the baseline methods while achieving comparable or even superior detection performance. Specifically, in Cityscapes to Foggy Cityscapes (C2F), NGLS reduces 70\% of trainable parameters and 4.45\% of peak memory in CAT while maintaining competitive detection performance. In IRG, trainable parameters and peak memory are reduced by 45\% and 11.9\%, respectively, with detection performance remaining competitive. For PETS, we reduce 93\% of the trainable parameters and 3\% of peak memory, surpassing the detection performance of baseline by 2.1\% mAP. In DRU, we reduce 98\% of the trainable parameters and 20\% of peak memory while achieving SOTA detection performance compared to previous methods.

In Cityscapes to Dusk Rainy (C2R), NGLS reduces 45\% of trainable parameters and 18\% of peak memory in IRG while maintaining competitive detection performance. Since existing DAOD methods do not report results on this benchmark, we apply NGLS only to IRG and present the corresponding results.

\noindent\textbf{Synthetic to Real Scenarios.} Data collection is often challenging, making synthetic data a valuable alternative. Existing methods adapt models pre-trained on synthetic data to real-world scenes to evaluate their adaptation capabilities. In this experiment, we use Sim10k as the source domain and adapt to Cityscapes Car (S2C). As shown in Table~\ref{tab:sim_2_city}, our method achieves competitive performance while significantly reducing trainable parameters by 44\% in IRG, 77\% in PETS, and 92\% in DRU, and peak memory reserved by 12\% in IRG, 4.4\% in PETS, and 20\% in DRU.

\begin{table}[t]
    \caption{\textbf{PASCAL VOC to Different Artistic Data.} Results of adaptation from realistic (PASCAL VOC) to artistic (Clipart or Watercolor) images. * : reproduced using official code. \textbf{Bold}: the best performance.}
    \centering
    \resizebox{\columnwidth}{!}{
    \begin{tabular}{c|c|c|c|ccc}
    \toprule
    & \multirow{2}{*}{Methods} & \multirow{2}{*}{Bench.} & Detector & Trainable & Peak Memory & \multirow{2}{*}{mAP} \\
    &&& (Backbone) & Params (M) $\downarrow$ & Reserved (MB) $\downarrow$& \\
    \hline
    \hline
    \multirow{6}{*}{SFOD} & IRG & & \multirow{3}{*}{FRCNN} & 60.3 & 6,428 & 31.5 \\
    & IRG$^*$ (Baseline) & P2C & & 60.3 & 6,428 & \textbf{31.7} \\
    & IRG$^*$ + NGLS & & & \textbf{33.5 (-44.4\%)} & \textbf{5,296 (-17.6\%)} & 30.1 \\
    \cline{2-7}
    & IRG & & \multirow{3}{*}{FRCNN} & 60.3 & 6,462 & \textbf{53} \\
    & IRG$^*$ (Baseline) & P2W & & 60.3 & 6,462 & 51 \\
    & IRG$^*$ + NGLS & & & \textbf{33.5 (-44.4\%)} & \textbf{5,330 (-17.5\%)} & 51.2 \\
    \bottomrule
    \end{tabular}
    }
    \label{tab:voc_2_art}
\end{table}

\begin{table}[t]
    \caption{\textbf{VisDrone to UAVDT.} Results of adaptation from different drone datasets. \textbf{Bold}: the best performance.}
    \centering
    \resizebox{\columnwidth}{!}{
    \begin{tabular}{c|c|c|cccc}
    \toprule
    \multirow{2}{*}{Methods} & \multirow{2}{*}{Bench.} & Detector & Trainable & Peak Memory & \multirow{2}{*}{mAP} & \multirow{2}{*}{FPS} \\
    && (Backbone) & Params (M) $\downarrow$ & Reserved (MB) $\downarrow$& \\
    \hline
    \hline
    CEASC & \multirow{6}{*}{V2U} & \multirow{2}{*}{\begin{tabular}{c} GFL V1 \\ (ResNet18)\end{tabular}} & 43 & 10,714 & 33.6 & \textbf{44.7} \\
    CEASC + NGLS & & & \textbf{1.2 (-97.2\%)} & \textbf{9,190 (-14.2\%)} & \textbf{34.4} & 43.8 \\
    \cline{1-1}
    \cline{3-7}
    CEASC & & \multirow{2}{*}{\begin{tabular}{c} RetinaNet \\ (ResNet18)\end{tabular}} & 42.9 & 10,902 & \textbf{36} & 40.8 \\
    CEASC + NGLS & & & \textbf{1.9 (-95.5\%)} & \textbf{9,376 (-14\%)} & 34.2 & \textbf{41.9} \\
    \cline{1-1}
    \cline{3-7}
    CEASC & & \multirow{2}{*}{\begin{tabular}{c} FSAF \\ (ResNet18)\end{tabular}} & 42.7 & 10,664 & \textbf{32.3} & 38.5 \\
    CEASC + NGLS & & & \textbf{1.2 (-97.1\%)} & \textbf{9,306 (-12.7\%)} & 31 & \textbf{44.1} \\
    \bottomrule
    \end{tabular}
    }
    \label{tab:vis_2_uavdt}
\end{table}

\noindent\textbf{Real to Artistic.} To demonstrate adaptation effectiveness, existing studies commonly evaluate their methods on benchmarks with a large domain gap between the source and target domains. A typical setting uses PASCAL VOC as the source domain and Clipart or Watercolor as the target domain. In this setting, we investigate whether our method can maintain competitive performance with fewer trainable parameters under the domain shift from real to artistic images. As shown in Table~\ref{tab:voc_2_art}, in PASCAL VOC to Clipart (P2C), applying our method to IRG yields nearly identical detection performance while reducing the number of trainable parameters by 44\% and GPU memory usage by 17\%. In PASCAL VOC to Watercolor (P2W), applying our method to IRG achieves comparable detection performance while reducing the number of trainable parameters by 44\% and GPU memory usage by 17\%.

\noindent\textbf{Adaptation on Drone Data.} To demonstrate the applicability and benefits of NGLS to other detection tasks, such as drone-based object detection, we use VisDrone as the source domain and UAVDT as the target domain, adopting CEASC as the baseline method for evaluation. As shown in Table~\ref{tab:vis_2_uavdt}, NGLS substantially reduces trainable parameters and peak GPU memory usage across all three detectors while maintaining competitive detection performance. Specifically, for GFLv1, we achieve a 97\% reduction in trainable parameters and a 14.2\% reduction in peak memory. For RetinaNet, the reductions are 95.5\% and 14\%, and for FSAF, they are 97\% and 12.7\%, respectively.

\begin{table}[]
    \caption{\textbf{Different Criteria for Selecting Layers.} We present experimental results on the Cityscapes to Foggy Cityscapes adaptation, comparing the performance of fine-tuning top-k high-similarity, top-k low-similarity, and randomly selected layers on the target domain.}
    \centering
    \scalebox{0.8}{
    \begin{tabular}{cccc}
    \toprule
    Method & Selection Criterion & Trainable Params (M) & mAP \\
    \hline
    \hline
    \multirow{4}{*}{PETS} & High Similarity & 2.9 & 42.2 \\
    & Low Similarity & 14.2 & 36.8 \\
    & Random Selection & 9.5 & 37.2 \\
    & Entire Model (Baseline) & 43.8 & 40.1 \\
    \hline
    \multirow{4}{*}{IRG} & High Similarity & 33.5 & 37.2 \\
    & Low Similarity & 28.8 & 35 \\
    & Random Selection & 31 & 35.6 \\
    & Entire Model (Baseline) & 60.3 & 37.2 \\
    \bottomrule
    \end{tabular}
    }
    \label{tab:ablation_3}
\end{table}

\begin{table}[]
    \caption{\textbf{Different Data for Selecting Layers.} We present experimental results on the Cityscapes to Foggy Cityscapes adaptation. ``Dataset'' refers to the dataset used for selecting layers. After selecting the layers, we fine-tune the selected layers on the target domain (Foggy Cityscapes). The results demonstrate that using either the Cityscapes dataset (source data) or auxiliary dataset (COCO, Daytime Sunny, and CelebA) for layer selection yields very similar results.}
    \centering
    \scalebox{0.7}{
    \begin{tabular}{c|c|c|cc}
    \toprule
    \multirow{2}{*}{Method} & Detector & \multirow{2}{*}{Dataset} & \multirow{2}{*}{Trainable Params (M)} & \multirow{2}{*}{mAP} \\
    & (Backbone) &  \\
    \hline
    \hline
    \multirow{4}{*}{PETS} & \multirow{4}{*}{\begin{tabular}{c} FRCNN \\ (VGG16)\end{tabular}} & COCO & 2.9 & 42.2 \\
    & & Daytime Sunny & 2.9 & 42 \\
    & & CelebA & 2.9 & 42.3 \\
    & & Cityscapes & 2.9 & 42.3 \\
    \hline
    \multirow{4}{*}{IRG} & \multirow{4}{*}{\begin{tabular}{c} FRCNN \\ (ResNet50)\end{tabular}} & COCO & 33.5 & 37.2 \\
    & & Daytime Sunny & 32.4 & 37.4 \\
    & & CelebA & 33.5 & 37.3 \\
    & & Cityscapes & 33.1 & 37.1 \\
    \bottomrule
    \end{tabular}
    }
    \label{tab:ablation_2}
\end{table}

\subsection{Ablation Studies}
\noindent\textbf{Different Criteria for Selecting Layers.} To validate that targeting high-similarity layers optimizes domain adaptation, we conduct a comparative analysis against two baseline configurations: fine-tuning low-similarity layers and fine-tuning randomly selected layers. Specifically, we isolate the top-3 highest similarity blocks, the top-3 lowest similarity blocks, and 3 randomly chosen blocks for localized parameter updates. This ablation study is evaluated on the challenging Cityscapes $\rightarrow$ Foggy Cityscapes adaptation benchmark. As demonstrated in Table~\ref{tab:ablation_3}, fine-tuning the high-similarity layers consistently outperforms both the low-similarity and randomized counterparts, confirming that these robust representation anchors yield superior adaptation performance.

\noindent\textbf{Different Data for Selecting Layers.} We conduct this ablation study on the Cityscapes to Foggy Cityscapes adaptation, where the model is pre-trained on labeled source data (Cityscapes) and then adapted to Foggy Cityscapes. To investigate whether using random data for layer selection affects performance, we use three different auxiliary datasets as well as the source data (Cityscapes) to select layers. As shown in Table~\ref{tab:ablation_2}, NGLS achieves similar detection performance across different auxiliary datasets, demonstrating its robustness to auxiliary data selection.

\subsection{Training Details}
\textcolor{black}{
We present the training efficiency in this section. As shown in Table~\ref{tab:computational_details}, we compare the trainable parameters and training time of our method against baseline approaches on C2F benchmark. By applying our method, only 55\% and 6.6\% of the total parameters are fine-tuned on the target domain compared to IRG and PETS, respectively, while achieving highly competitive performance. Furthermore, since our method does not integrate any extra modules (e.g., adapters) into the architecture, its inference time and FLOPs are entirely identical to those of the baseline methods.}
\begin{table}[h]
    \caption{\textcolor{black}{Comparison of training details for C2F adaptation. We report the mAP on target domain. ``Training time'' refers to the duration required to reach peak performance.}}
    \scalebox{0.65}{
    \begin{tabular}{ccccc}
    \toprule
    Methods & mAP & Backbone & Training time (min) & Trainable Params (M) \\
    \hline
    IRG & 37.2 & ResNet50 & 218.505 & 60.3 \\
    IRG (NGLS) & 37.2 & ResNet50 & \textbf{160.237} & \textbf{33.5} \\
    \midrule
    PETS & 40.1 & VGG16 & 175.744 & 43.8 \\
    PETS (NGLS) & 42.2 & VGG16 & \textbf{65.904} & \textbf{2.9} \\
    \bottomrule
    \end{tabular}
    }
    \label{tab:computational_details}
\end{table}

%% file: sec/5_conclusion.tex
\section{Conclusion}
We propose Noise-Guided Layer Selection (NGLS), a simple yet effective method for identifying and fine-tuning only the most critical backbone layers in Domain Adaptive Object Detection. By measuring each layer’s stability under Gaussian noise, NGLS selects a subset of layers for adaptation, significantly reducing trainable parameters and GPU memory usage while maintaining or even improving detection performance. Extensive experiments on SFOD and UDAOD baseline methods validate the effectiveness and generality of our approach. NGLS offers a practical, parameter-efficient solution for adapting object detectors to new domains. \\

\noindent\textbf{Limitations.} Our method is inherently constrained by the upper bound of adapting only the backbone. For example, in PETS, fine-tuning only the backbone yields slightly lower performance than adapting the entire model, which leads to a modest drop in target domains, such as the Sim10k to Cityscapes Car adaptation.

%% file: sec/6_appendix.tex
\clearpage
\setcounter{page}{1}

\newcommand\SuppTeaserWidth{.33\textwidth}
\twocolumn[{%
\renewcommand\twocolumn[1][]{#1}%
\maketitlesupplementary
 \begin{center}

\begin{tabular}{@{}c@{}c@{}c@{}}
\multicolumn{3}{c}{{\normalsize Before Adaptation}} \\
     \parbox[c]{\SuppTeaserWidth}{
    \includegraphics[width=\SuppTeaserWidth]{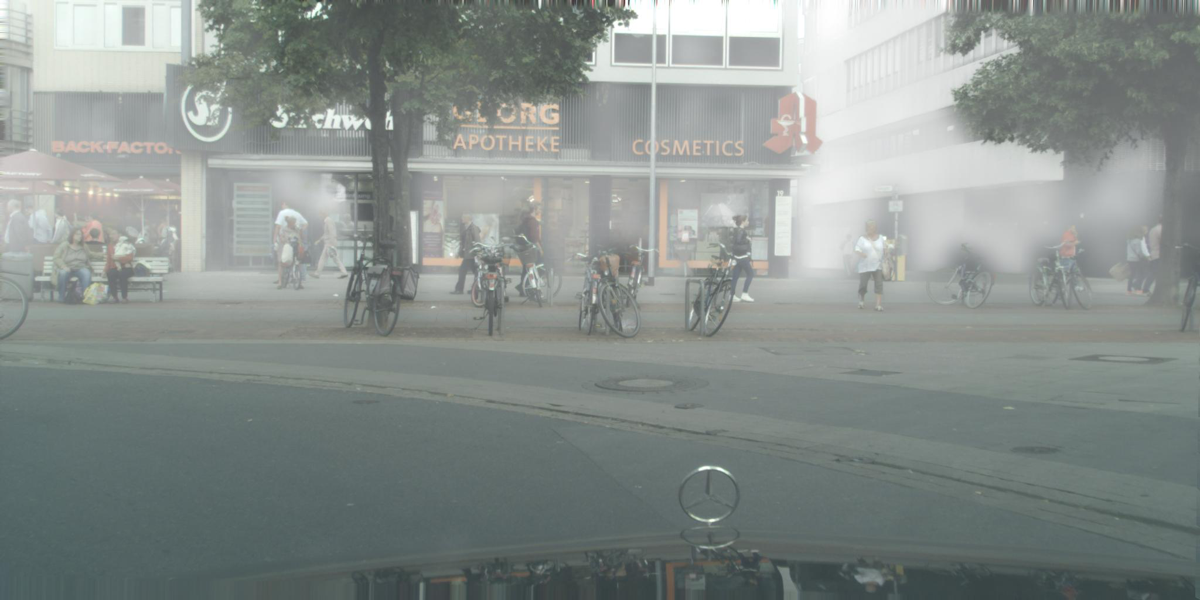} 
    } & 
    \parbox[c]{\SuppTeaserWidth}{
    \includegraphics[width=\SuppTeaserWidth]{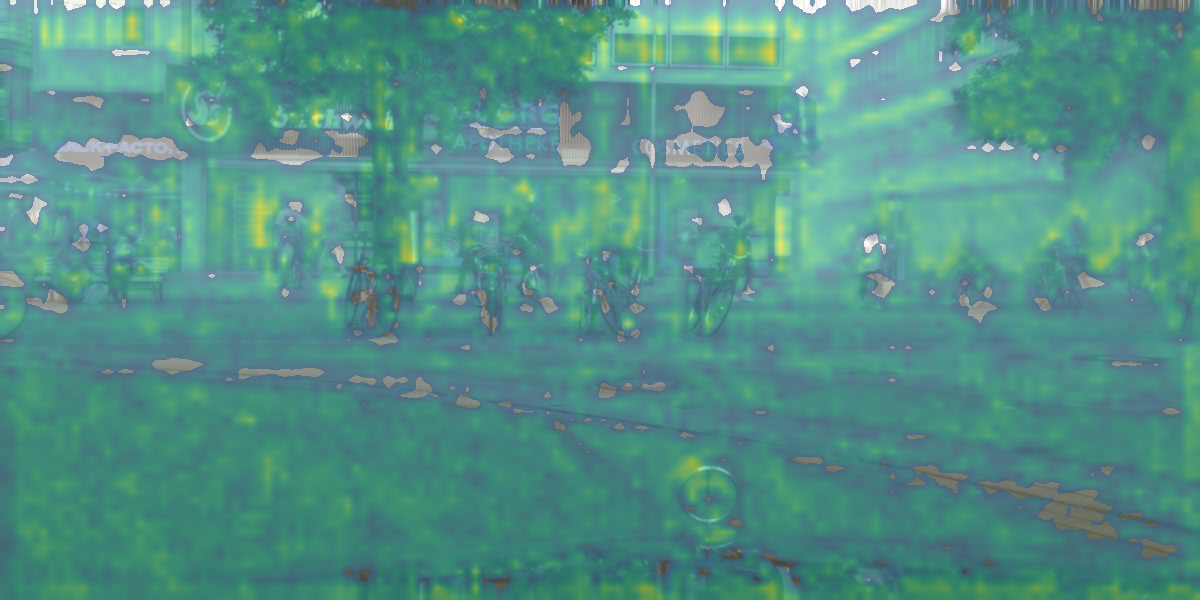} 
    } & 
    \parbox[c]{\SuppTeaserWidth}{
    \includegraphics[width=\SuppTeaserWidth]{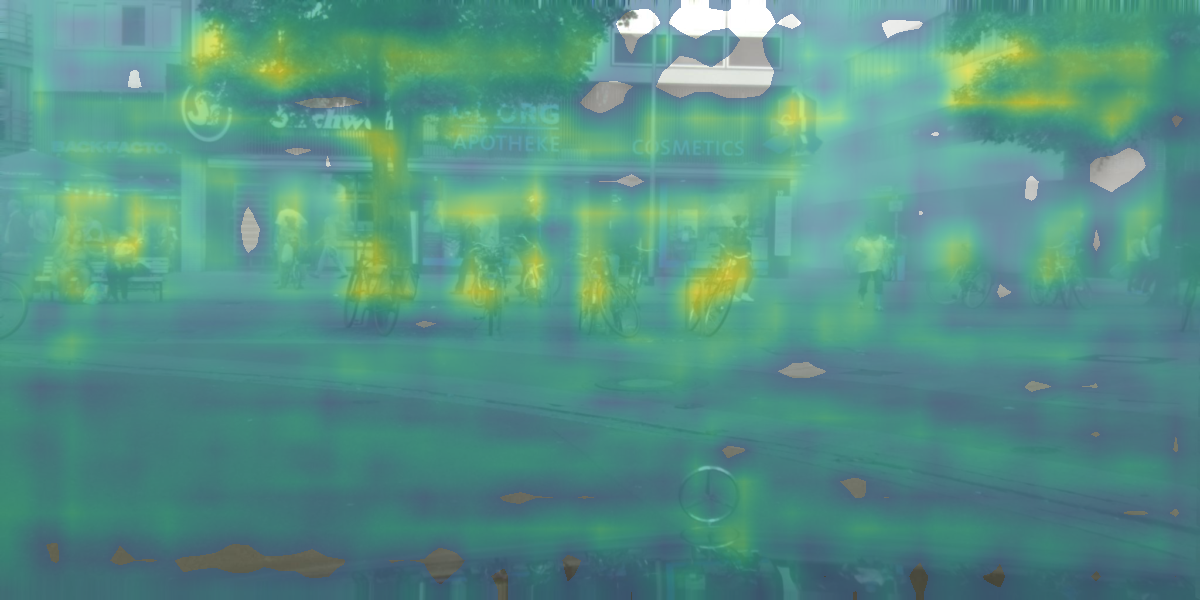} 
    } \\ 
 {\normalsize Image} & {\normalsize Low-Similarity Layers} &  {\normalsize High-Similarity Layers}\\
   \multicolumn{3}{c}{{\normalsize After Adaptation}} \\
     \parbox[c]{\SuppTeaserWidth}{
    \includegraphics[width=\SuppTeaserWidth]{fig/supplementary/hanover_27481.png} 
    } & 
    \parbox[c]{\SuppTeaserWidth}{
    \includegraphics[width=\SuppTeaserWidth]{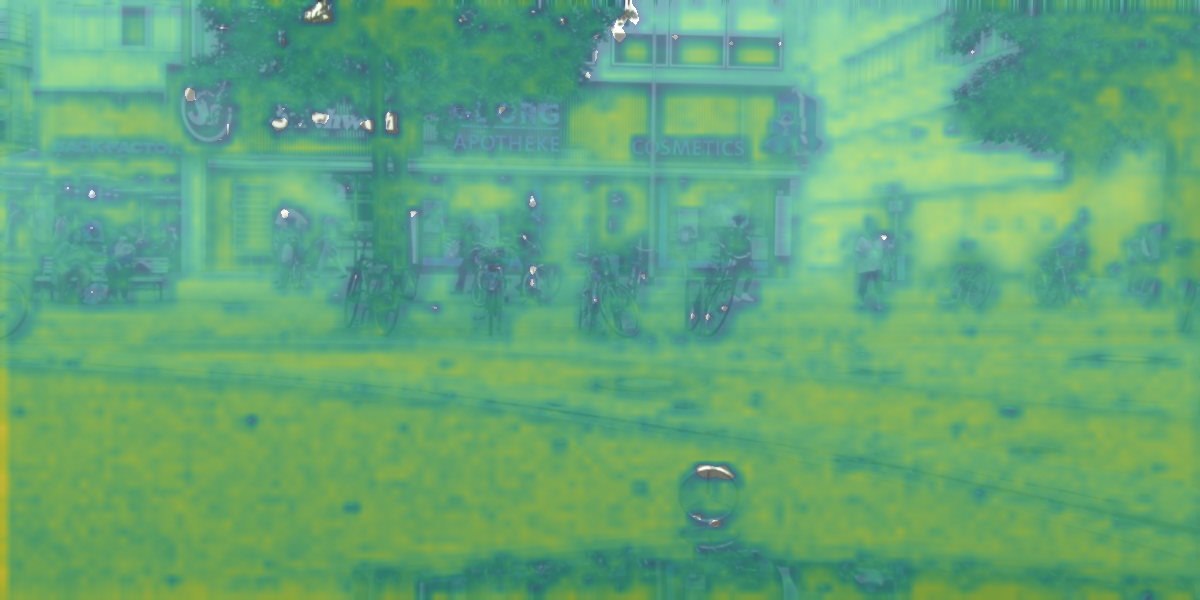} 
    } & 
    \parbox[c]{\SuppTeaserWidth}{
    \includegraphics[width=\SuppTeaserWidth]{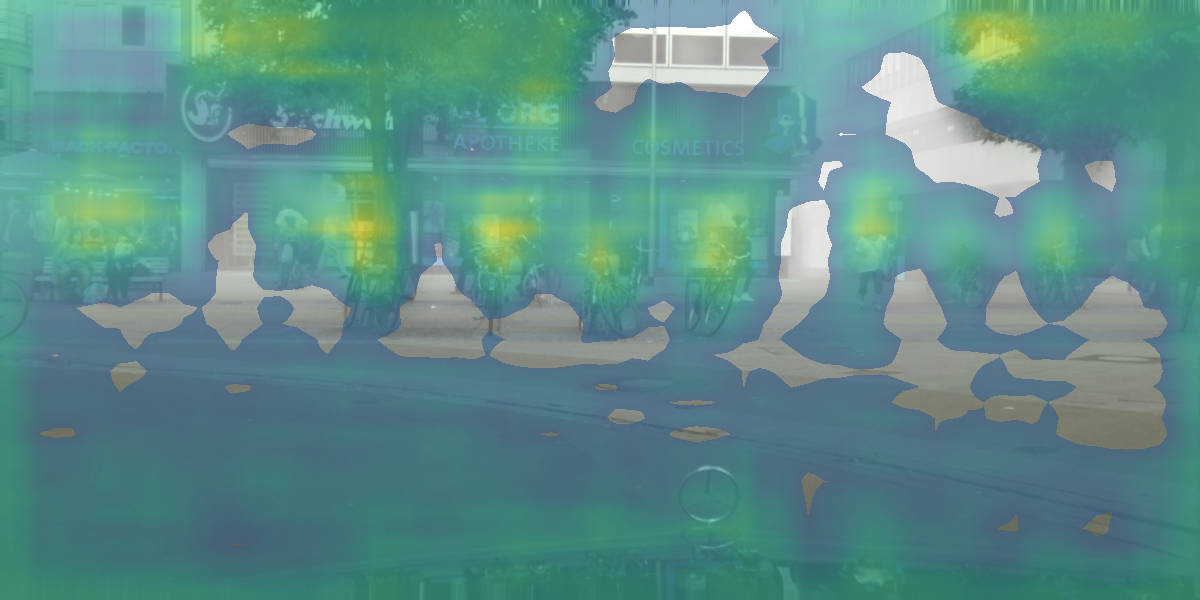} 
    } \\ 
 {\normalsize Image} & {\normalsize Low-Similarity Layers} &  {\normalsize High-Similarity Layers}\\
\end{tabular}
\captionof{figure}{\textbf{Activation Maps from Low-Similarity and High-Similarity Layers Before and After Adaptation.}
We visualize representative layers that exhibit different responses to clean and noise-injected inputs. After adaptation, the high-similarity layers show stronger and more localized activation on foreground objects, which directly benefits object detection performance. We select low-similarity layers (res3.1.conv3) and high-similarity layers (res4.5.conv3) within ResNet50 for visualization. 
More examples are provided in Figure~\ref{fig:sup_1} and~\ref{fig:sup_2}.
}
\label{fig:supp_teaser}
\end{center}
}]

\section*{Overview}
In Section~\ref{sup_sec:a}, we visualize activation maps from several layers within ResNet50, presenting the key observations from our analysis. In Section~\ref{sup_sec:b}, we present the training curves of two baseline DAOD methods (IRG and PETS) to demonstrate the stability of their performance after integrating NGLS. In Section C, we analyze layer-wise similarity across different backbones. Finally, in Section~\ref{sup_sec:c}, we present the complete detection performance by reporting the Average Precision (AP) for each foreground class across all adaptation benchmarks.

\section{Feature Activation Visualization}
\label{sup_sec:a}
\begin{figure*}
    \centering
    \captionsetup[subfigure]{justification=centering}
    \subcaptionbox{Low-similarity layers before adaptation}
    [1.0\textwidth]{%
        \begin{minipage}[t]{1.0\textwidth}
            \centering
            \includegraphics[height=3cm]{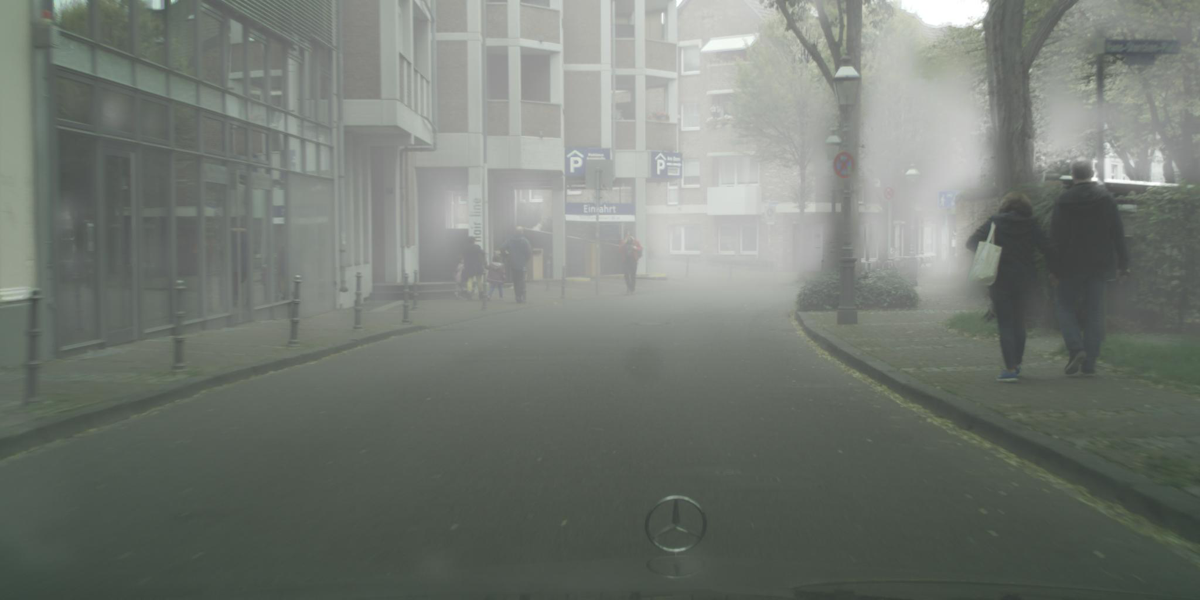}%
            \includegraphics[height=3cm]{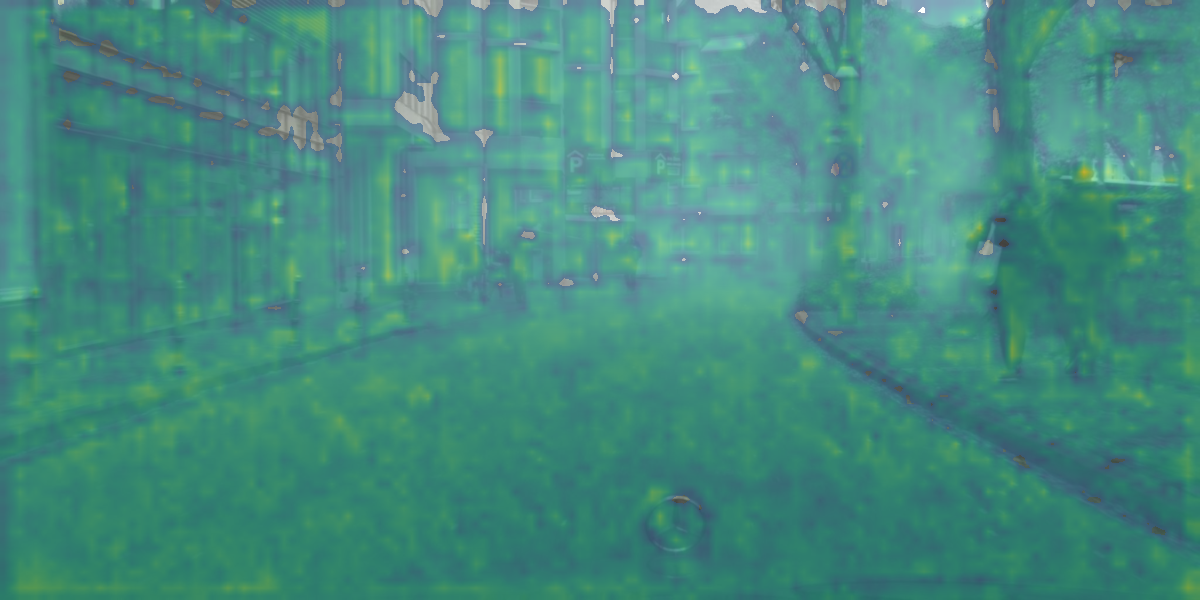}%
            \includegraphics[height=3cm]{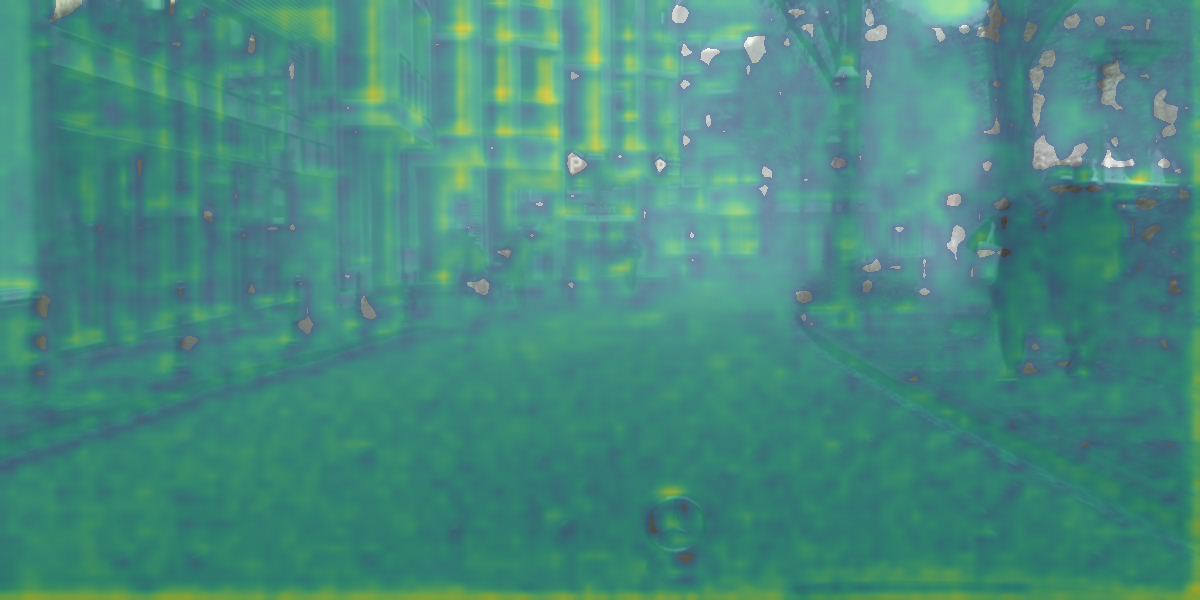} \\
            \includegraphics[height=3cm]{fig/supplementary/hanover_27481.png}%
            \includegraphics[height=3cm]{fig/supplementary/hanover_0_27481_low_layer_1.png}%
            \includegraphics[height=3cm]{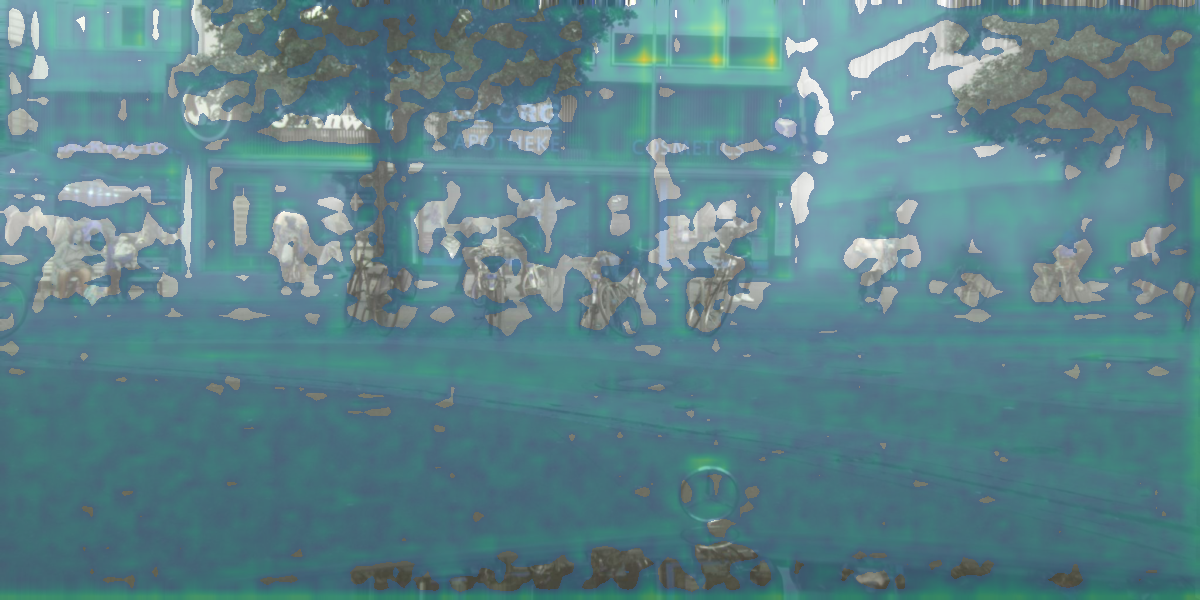} \\
            \includegraphics[height=3cm]{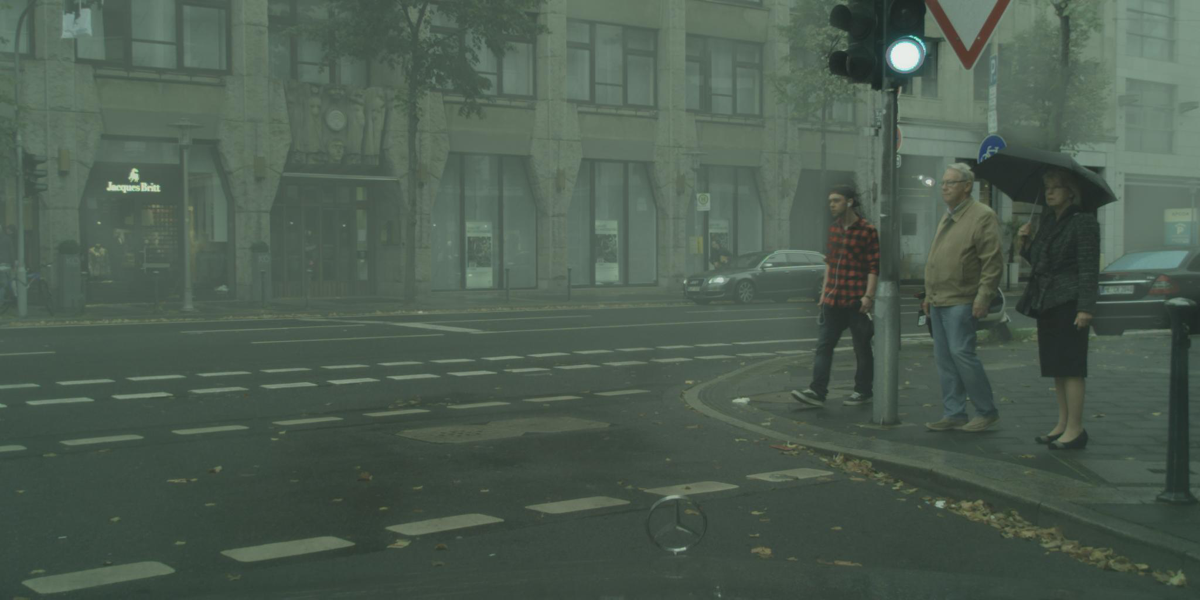}%
            \includegraphics[height=3cm]{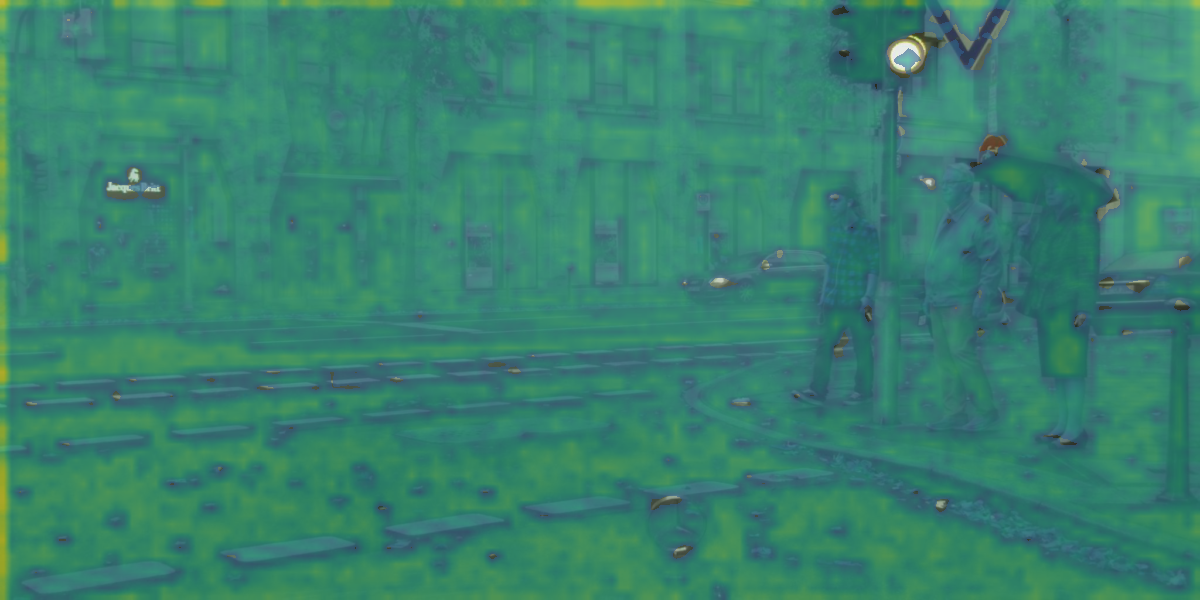}%
            \includegraphics[height=3cm]{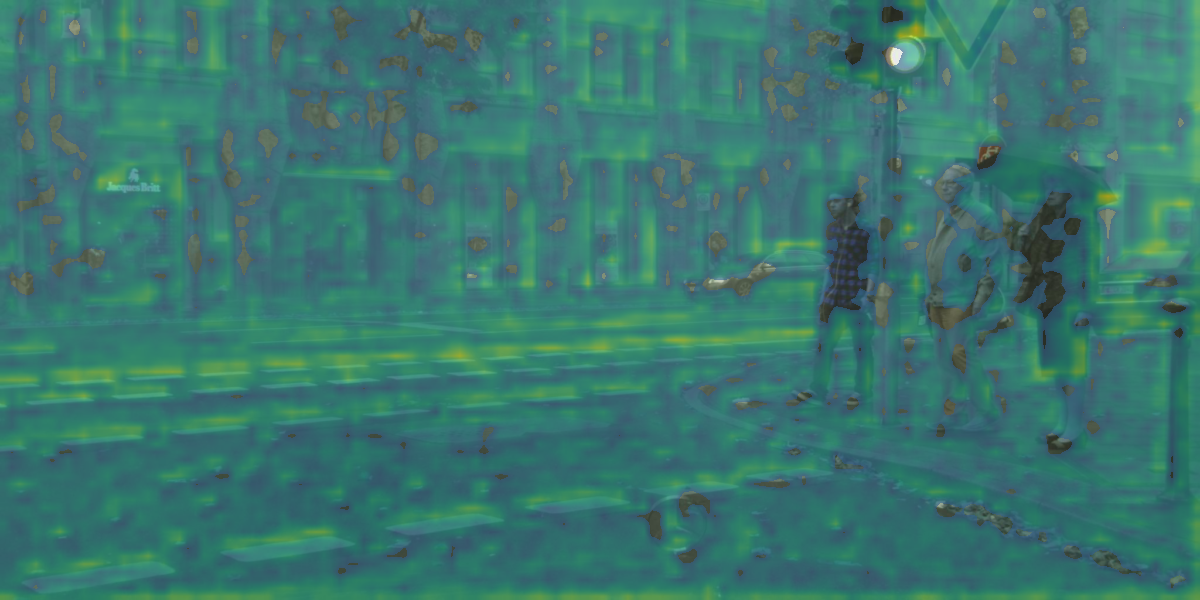} \\
        \end{minipage}%
    } \\
    \subcaptionbox{Low-similarity layers after adaptation.}[1.0\textwidth]{%
        \begin{minipage}[t]{1.0\textwidth}
            \centering
            \includegraphics[height=3cm]{fig/supplementary/aachen_93_19.png}%
            \includegraphics[height=3cm]{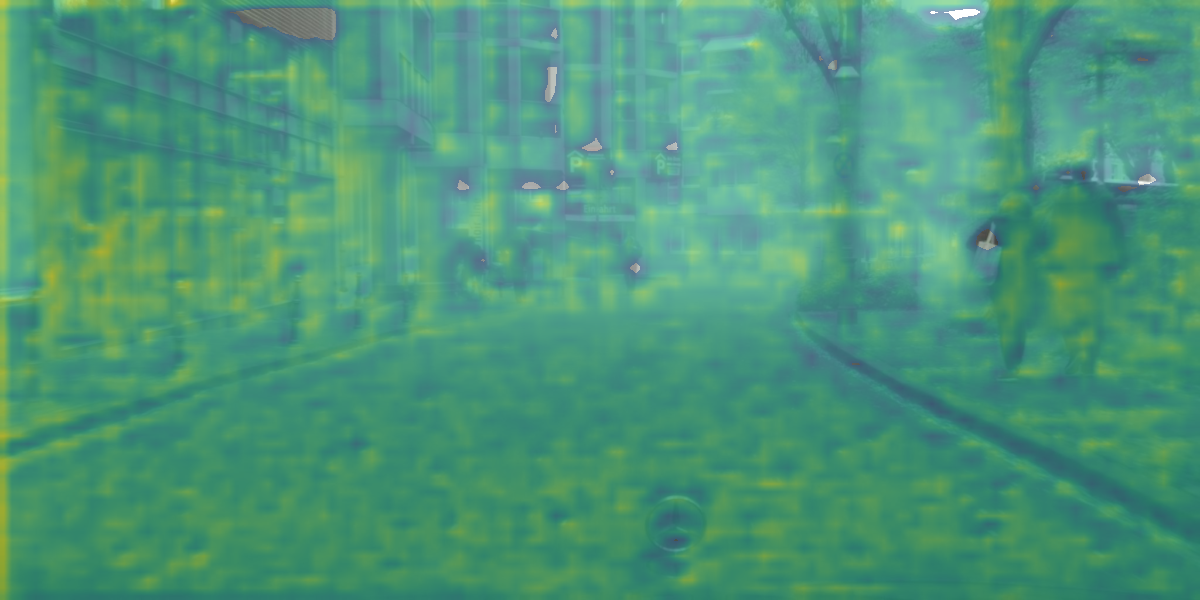}%
            \includegraphics[height=3cm]{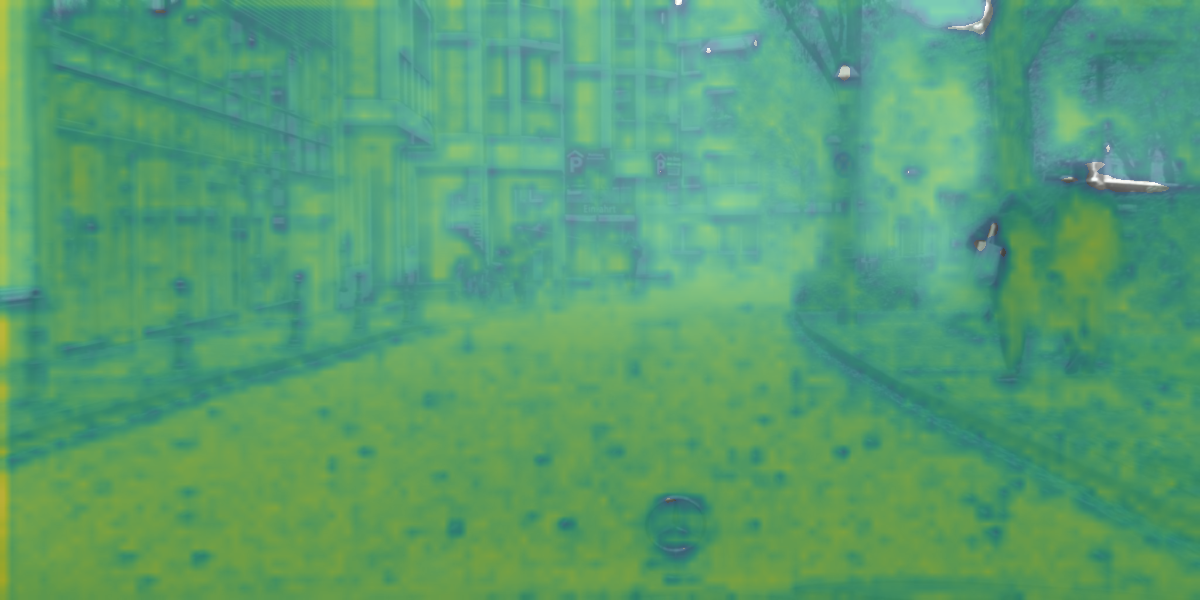} \\
            \includegraphics[height=3cm]{fig/supplementary/hanover_27481.png}%
            \includegraphics[height=3cm]{fig/supplementary/hanover_0_27481_low_layer_after_1.png}%
            \includegraphics[height=3cm]{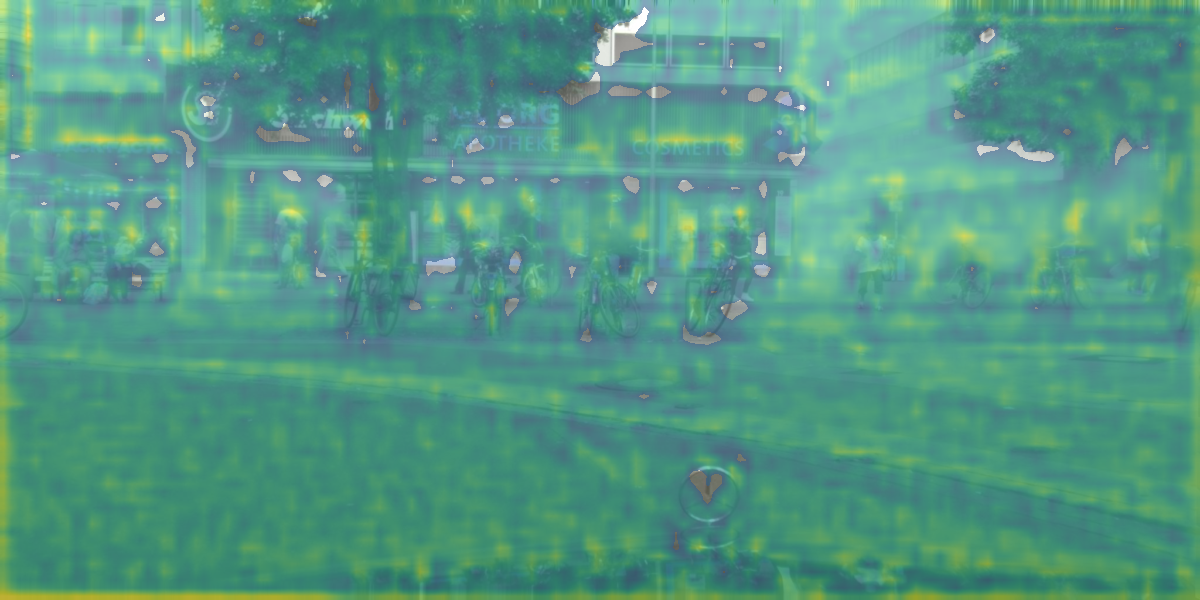} \\
            \includegraphics[height=3cm]{fig/supplementary/dusseldorf_71_19.png}%
            \includegraphics[height=3cm]{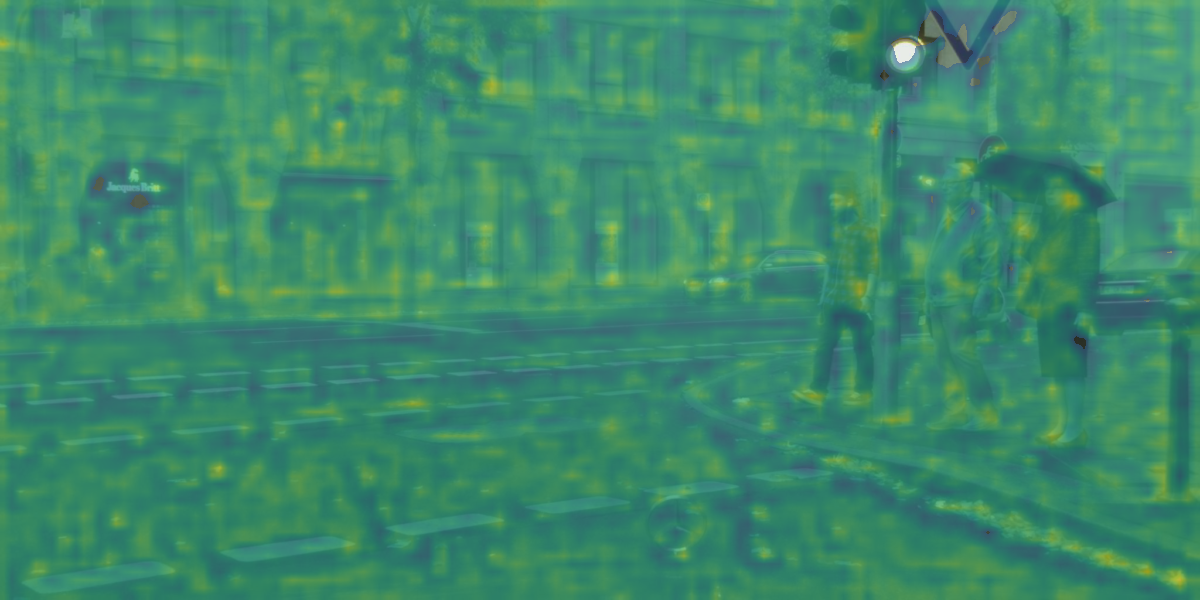}%
            \includegraphics[height=3cm]{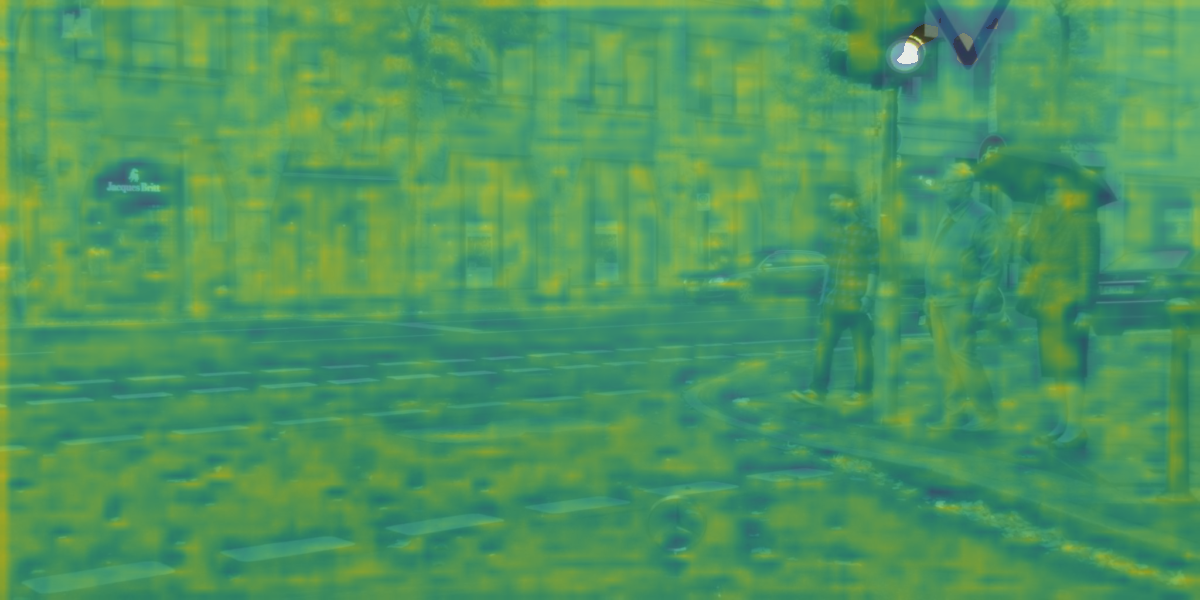} \\
        \end{minipage}%
    }
    \caption{\textbf{Activation Map from Low-Similarity Layers.} We present activation maps from layers that respond differently to both clean and noise-injected inputs. After adaptation, the low-similarity layers have similar activation, resulting in less performance gain. We select four low-similarity layers within ResNet50 (res3.0.conv1, res3.0.conv2, res3.1.conv3, res3.3.conv2) for visualization.}
    \label{fig:sup_1}
\end{figure*}

\begin{figure*}
    \centering
    \captionsetup[subfigure]{justification=centering}
    \subcaptionbox{High-similarity layers before adaptation}
    [1.0\textwidth]{%
        \begin{minipage}[t]{1.0\textwidth}
            \centering
            \includegraphics[height=3cm]{fig/supplementary/aachen_93_19.png}%
            \includegraphics[height=3cm]{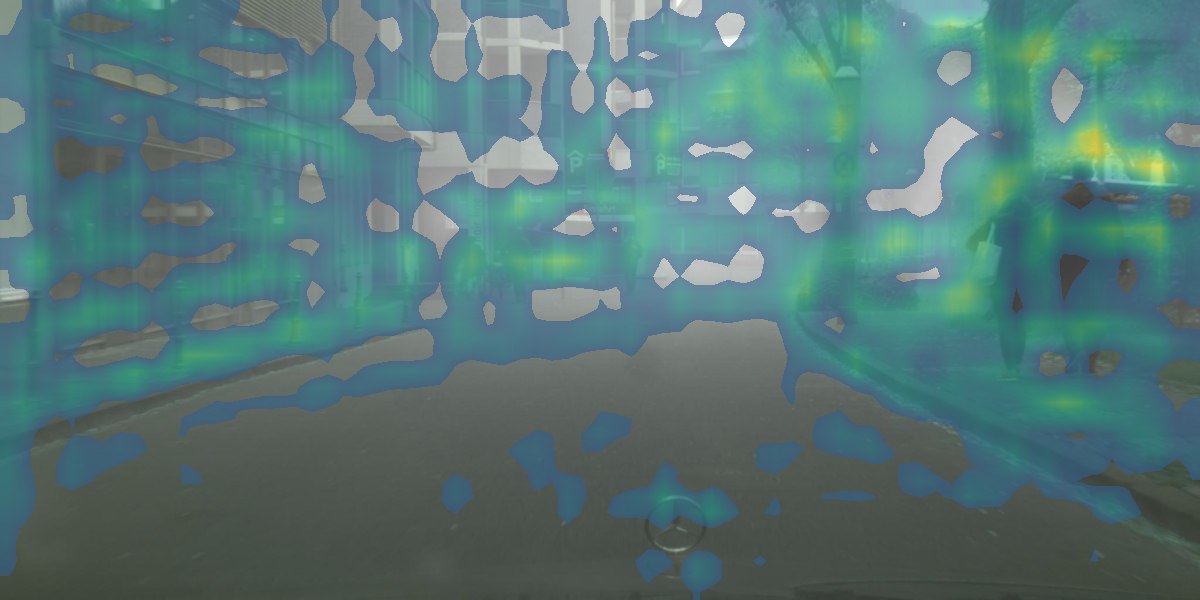}%
            \includegraphics[height=3cm]{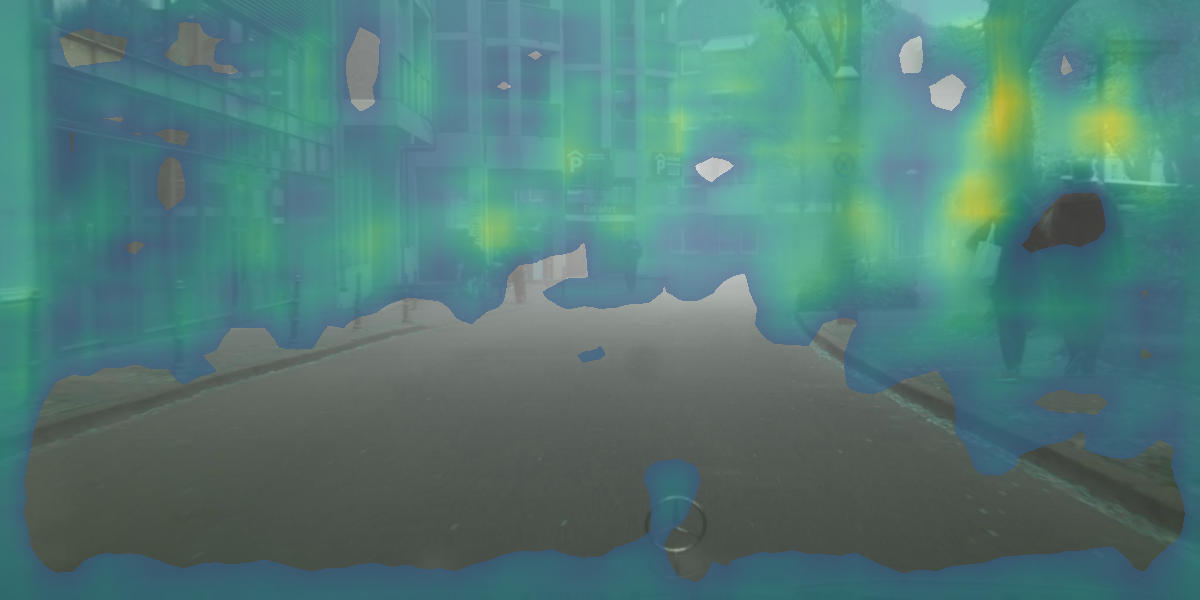} \\
            \includegraphics[height=3cm]{fig/supplementary/hanover_27481.png}%
            \includegraphics[height=3cm]{fig/supplementary/hanover_27481_high_layer_before_1.png}%
            \includegraphics[height=3cm]{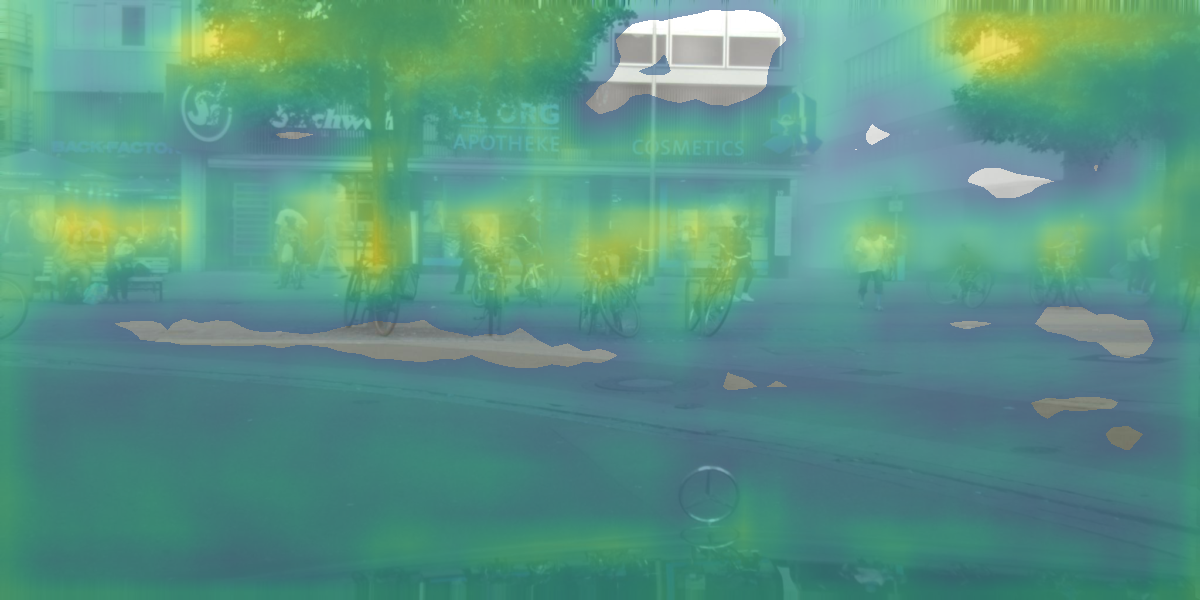} \\
            \includegraphics[height=3cm]{fig/supplementary/dusseldorf_71_19.png}%
            \includegraphics[height=3cm]{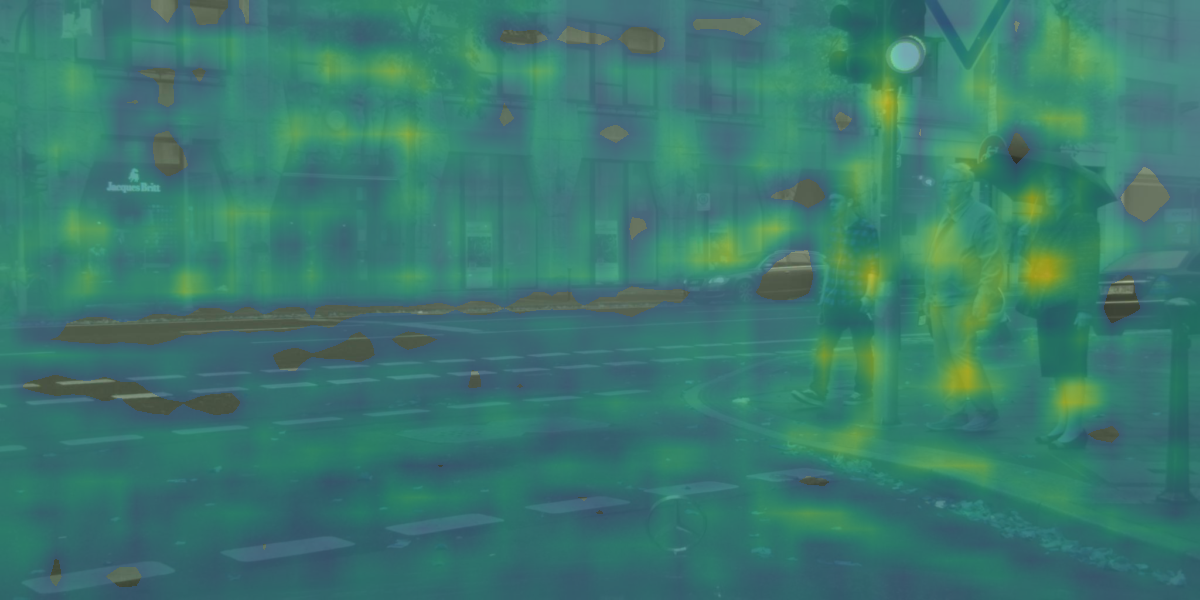}%
            \includegraphics[height=3cm]{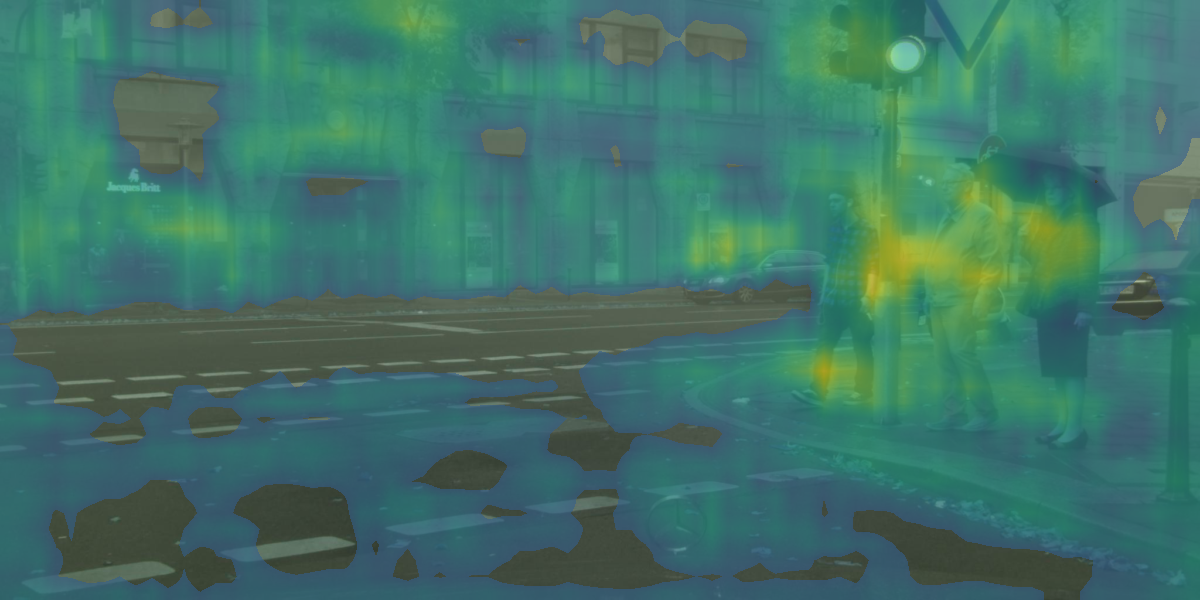} \\
        \end{minipage}%
    } \\
    \subcaptionbox{High-similarity layers after adaptation.}[1.0\textwidth]{%
        \begin{minipage}[t]{1.0\textwidth}
            \centering
            \includegraphics[height=3cm]{fig/supplementary/aachen_93_19.png}%
            \includegraphics[height=3cm]{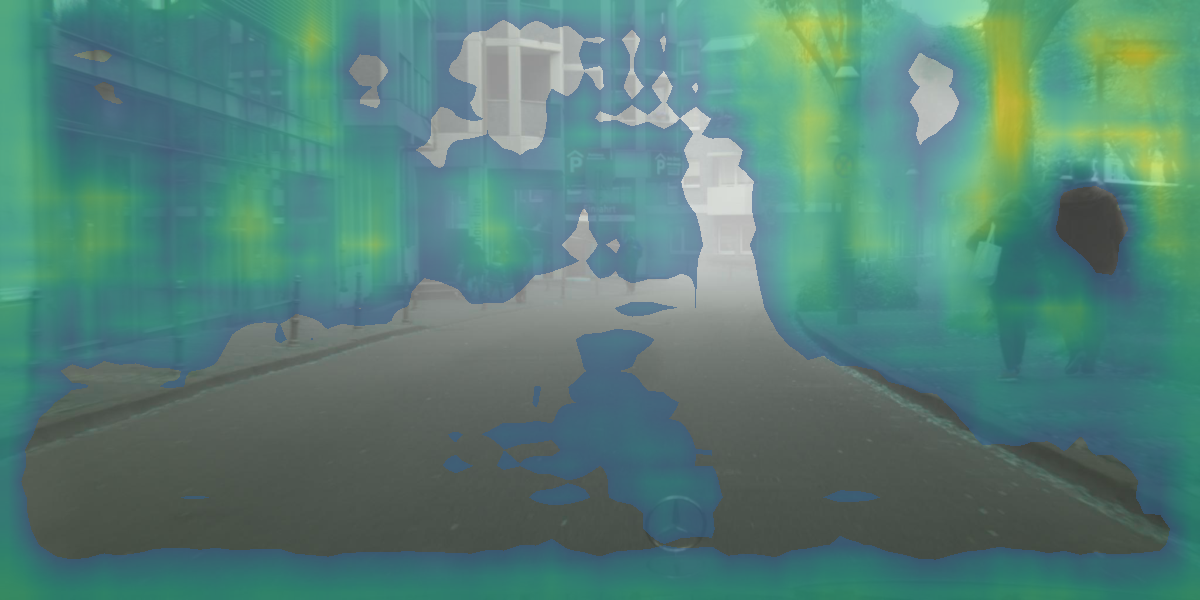}%
            \includegraphics[height=3cm]{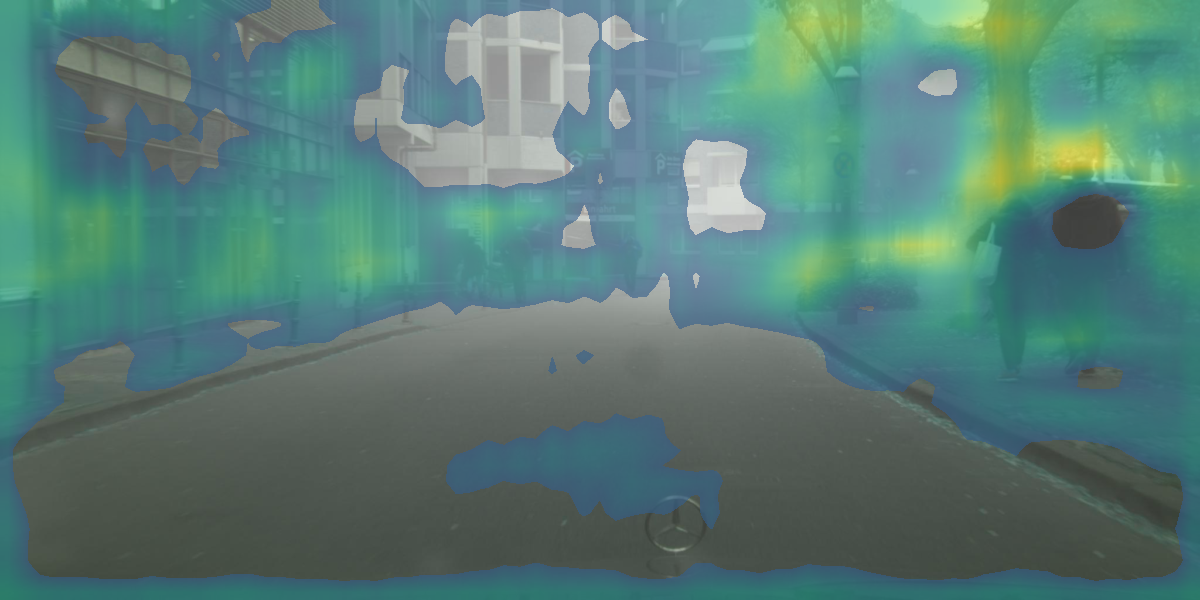} \\
            \includegraphics[height=3cm]{fig/supplementary/hanover_27481.png}%
            \includegraphics[height=3cm]{fig/supplementary/hanover_0_27481_high_layer_1.png}%
            \includegraphics[height=3cm]{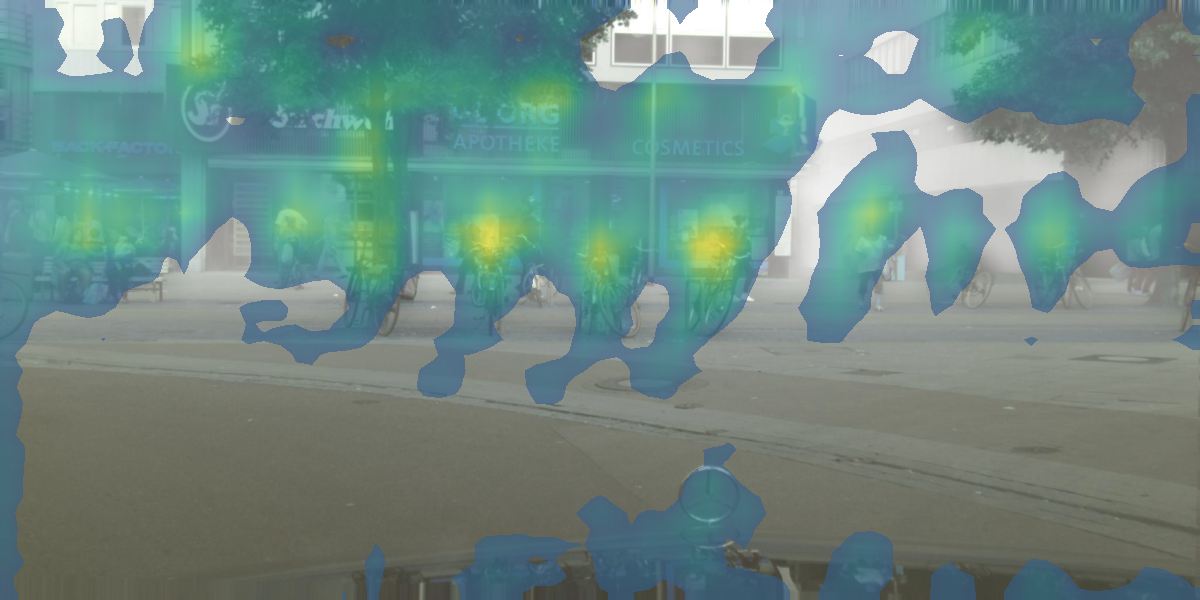} \\
            \includegraphics[height=3cm]{fig/supplementary/dusseldorf_71_19.png}%
            \includegraphics[height=3cm]{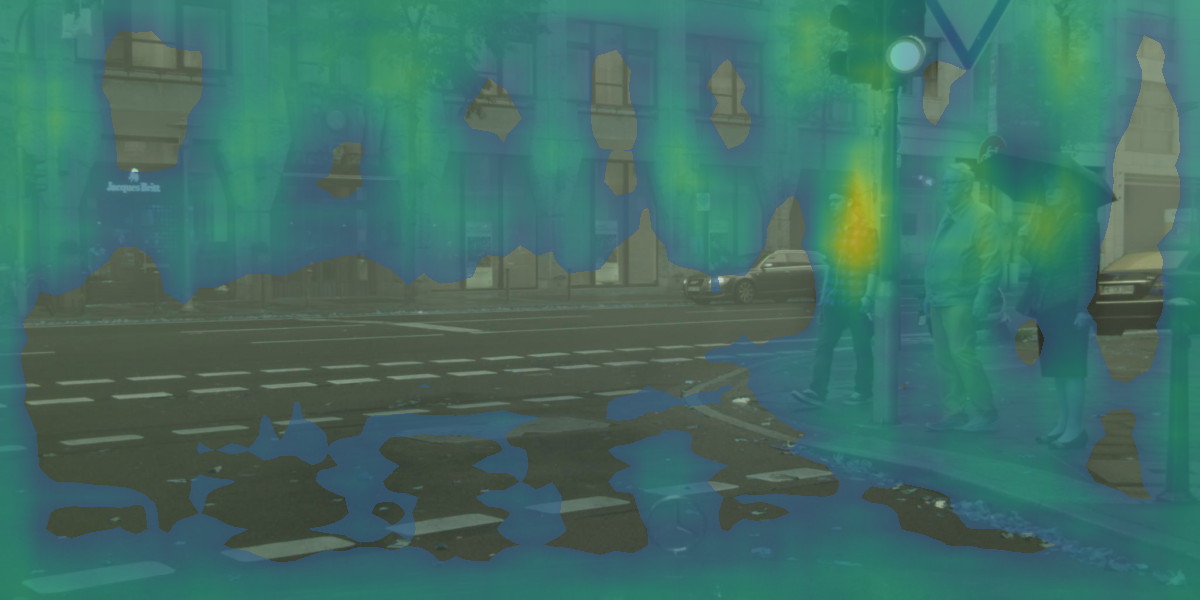}%
            \includegraphics[height=3cm]{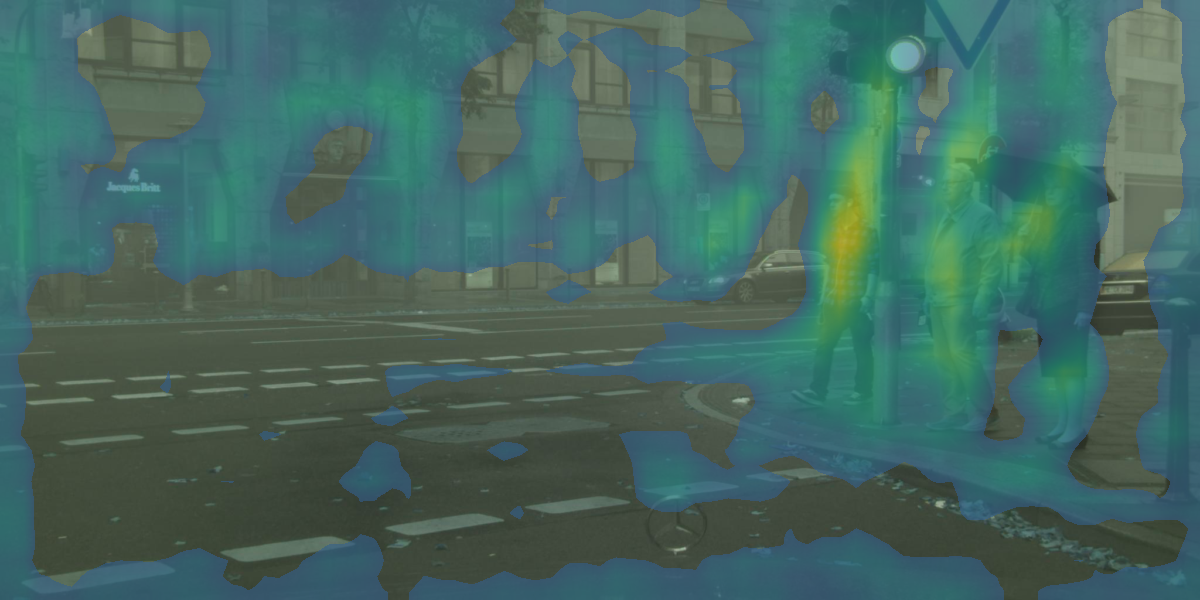} \\
        \end{minipage}%
    }
    \caption{\textbf{Activation Map from High-Similarity Layers.} We present activation maps from layers that respond consistently to both clean and noise-injected inputs. After adaptation, the high-similarity layers show stronger and more localized activation on foreground objects, which directly benefits object detection performance. We select four high-similarity layers within ResNet50 (res4.5.conv3, res4.4.conv1, res4.3.conv2, res4.2.conv2) for visualization.}
    \label{fig:sup_2}
\end{figure*}

To understand the behavioral differences between low-similarity and high-similarity layers, we visualize their activation maps. In this experiment, we use the ResNet50 backbone for analysis. As shown in Figure~\ref{fig:supp_teaser} (right column), high-similarity layers, which respond consistently to clean versus noise-injected inputs, exhibit stronger activation (green indicates higher activation) on foreground objects, suggesting that these layers better capture task-relevant features. After adaptation, they localize foreground objects more precisely. In contrast, low-similarity layers tend to activate across the entire image, as shown in Figure~\ref{fig:supp_teaser} (middle column). Even after adaptation, they continue to emphasize the global image layout rather than object-specific regions. More supporting examples are provided in Figure~\ref{fig:sup_1} and~\ref{fig:sup_2}. 

Motivated by these observations, we fine-tune only the high-similarity layers for the target domain while keeping the remaining layers frozen.

\begin{figure}[h]
    \centering
    \captionsetup[subfigure]{justification=centering}
    \subcaptionbox{C2F}[0.23\textwidth]{
    \includegraphics[width=\linewidth]{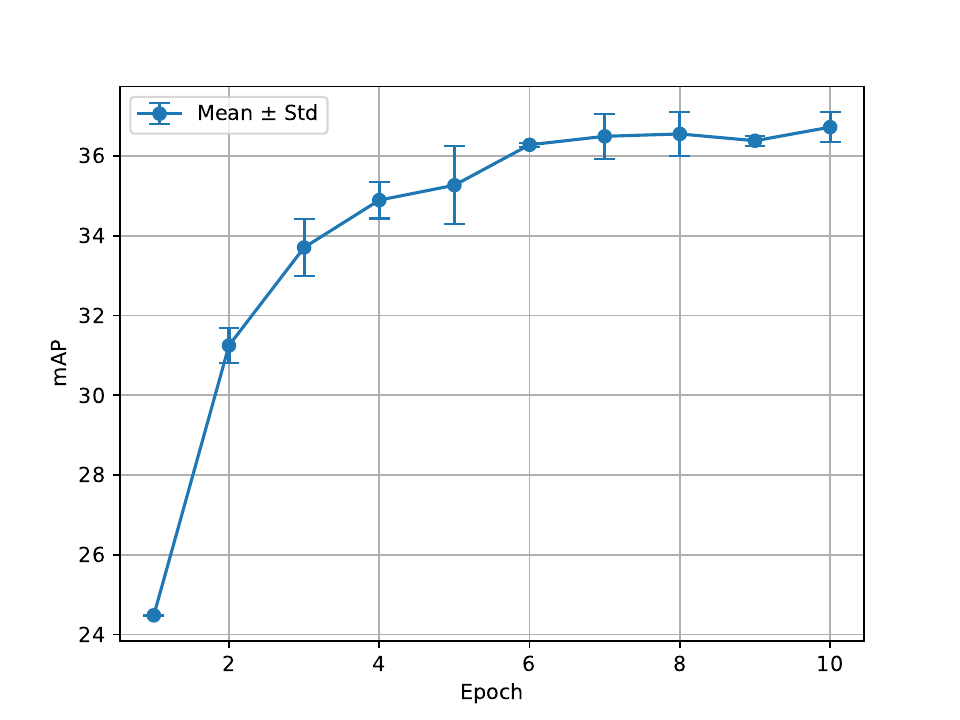}
    }
    \subcaptionbox{S2C}[0.23\textwidth]{
    \includegraphics[width=\linewidth]{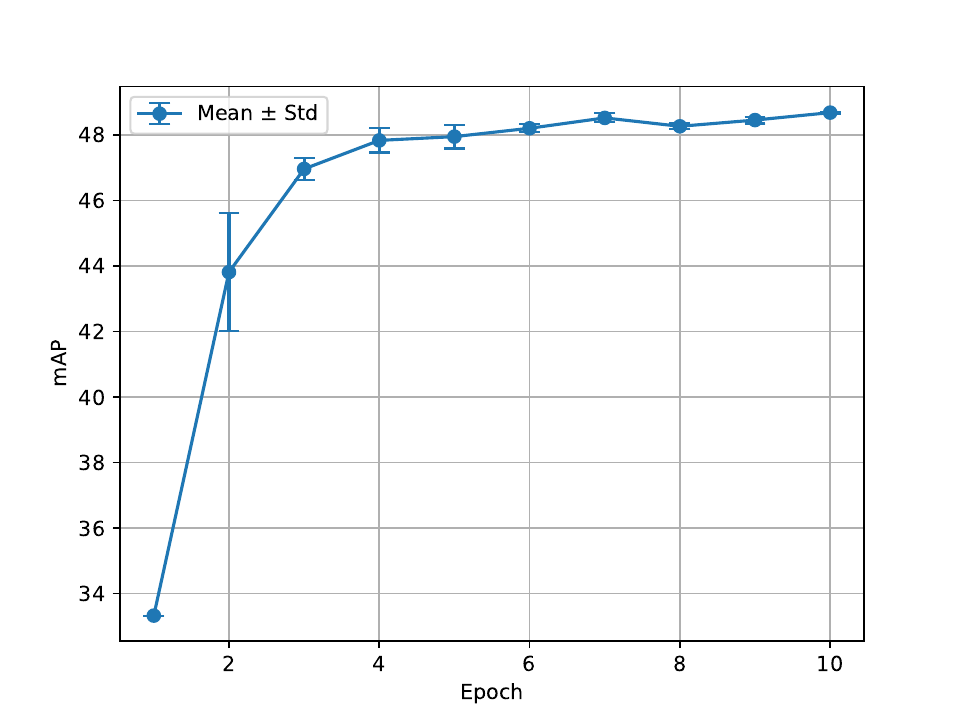}
    }
    \caption{\textbf{Training Curves and Error Bars.} Mean and standard deviation of the IRG training curves over three runs. The y-axis denotes mAP, and the x-axis represents the training epochs.}
    \label{fig:irg_curves}
\end{figure}


\begin{figure}[h]
    \centering
    \captionsetup[subfigure]{justification=centering}
    \subcaptionbox{C2F}[0.23\textwidth]{
    \includegraphics[width=\linewidth]{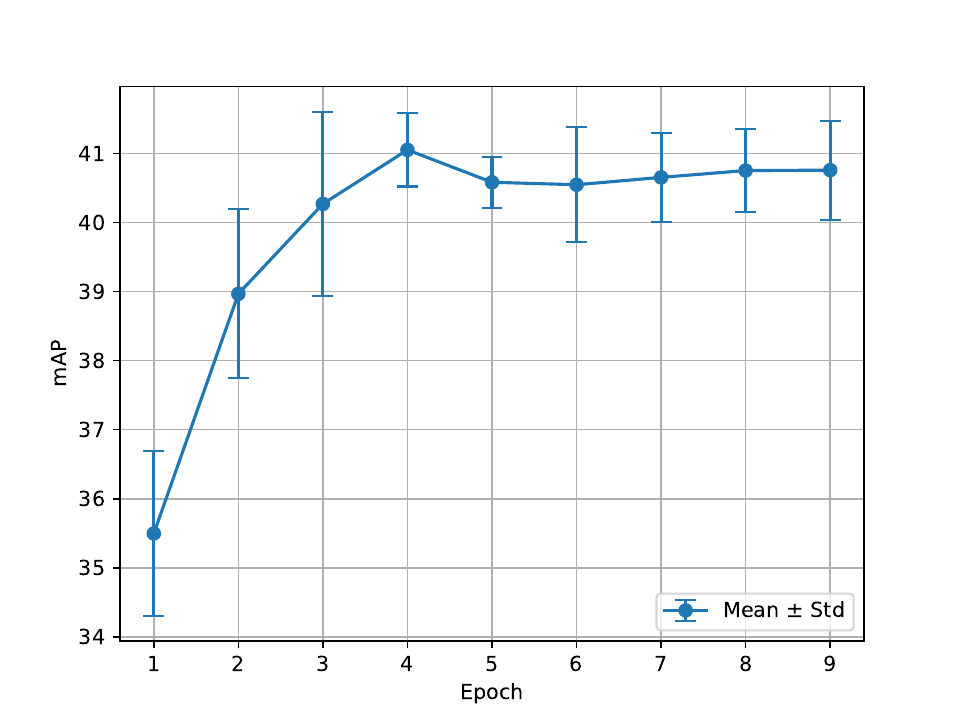}
    }
    \subcaptionbox{S2C}[0.23\textwidth]{
    \includegraphics[width=\linewidth]{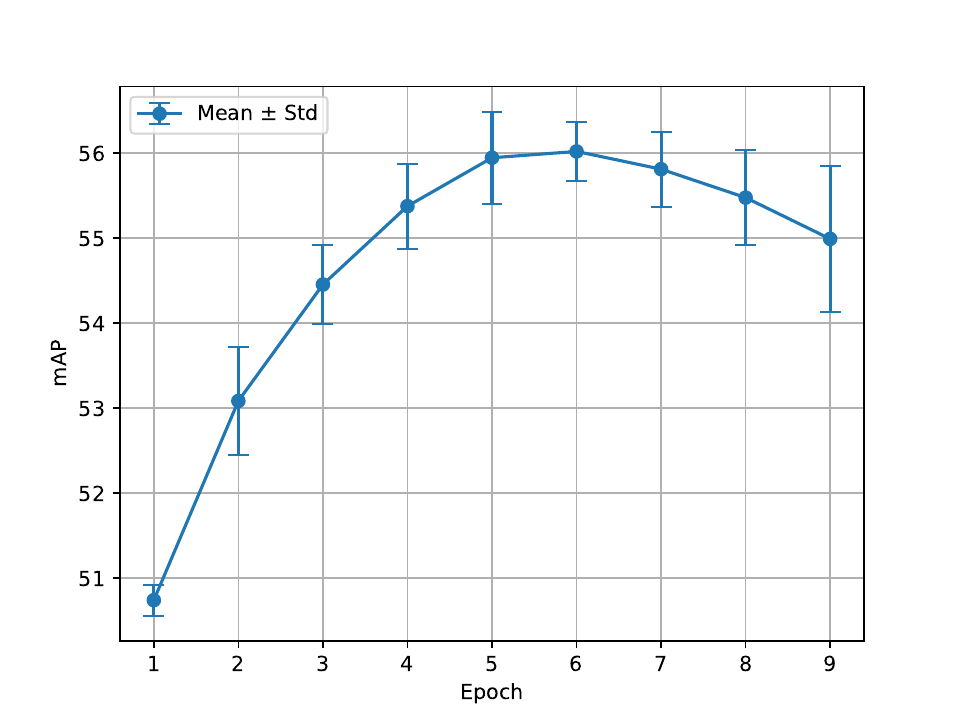}
    }
    \caption{\textbf{Training Curves and Error Bars.} Mean and standard deviation of the PETS training curves over three runs. The y-axis denotes mAP, and the x-axis represents the training epochs.}
    \label{fig:pets_curves}
\end{figure}

\section{Training Curves and Error Bars}
\label{sup_sec:b}
We apply NGLS to IRG and PETS and present their training curves on the C2F and S2C adaptation benchmarks. Each experiment is conducted three times using the same hyperparameters and training settings. The mean and standard deviation of the training curves across different benchmarks for PETS and IRG are shown in Figures~\ref{fig:irg_curves} and~\ref{fig:pets_curves}, respectively. For each run, we select the best-performing epoch based on the target domain evaluation and compute the mean and standard deviation of the resulting mAP values.

\section{Layer Analysis}
\begin{figure}
    \centering
    \captionsetup[subfigure]{justification=centering, margin={0.45cm, 0cm}}
    \subcaptionbox{FRCNN (VGG16)}[0.235\textwidth]{
    \includegraphics[width=\linewidth]{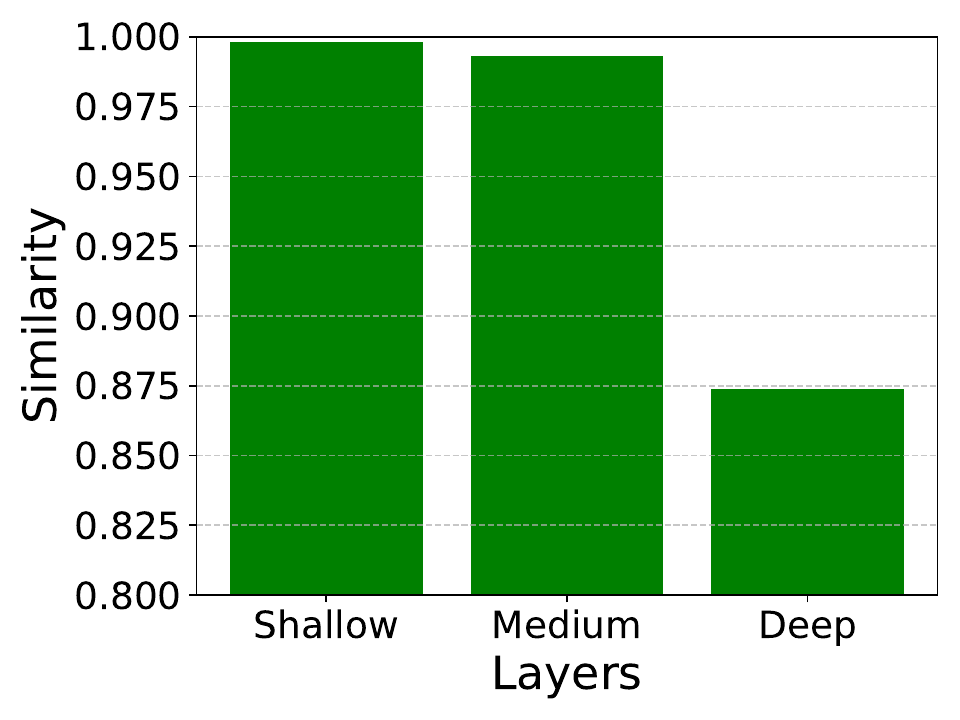}
    }
    \subcaptionbox{FRCNN (ResNet50)}[0.235\textwidth]{
    \includegraphics[width=\linewidth]{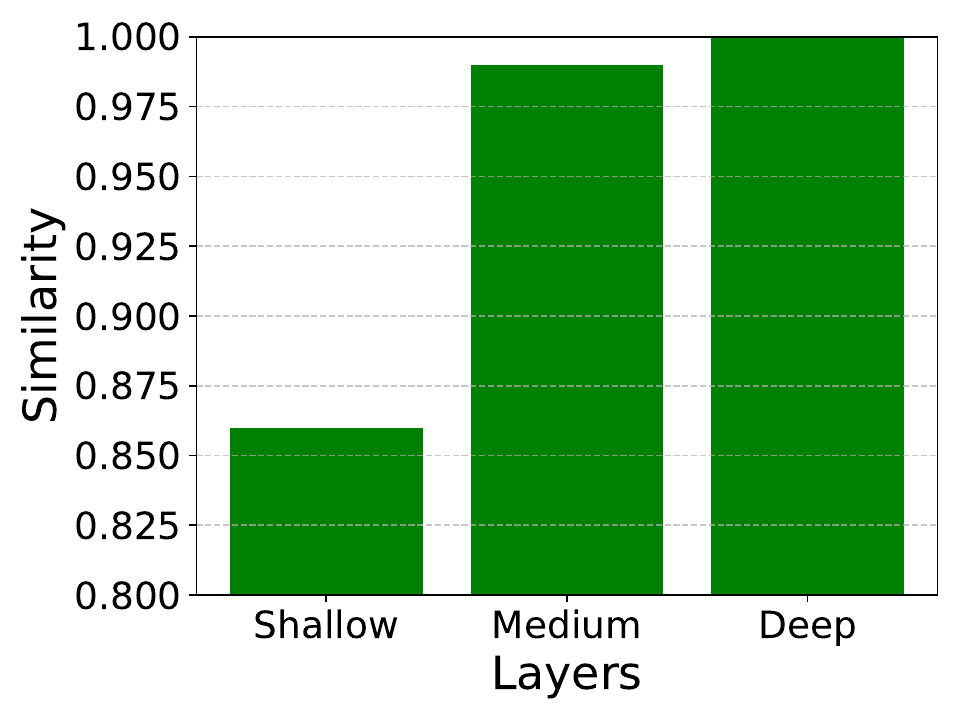}
    }
    \caption{\textbf{Layer Analysis.} We present layer-wise similarity results for different backbones (ResNet-50 and VGG16). Based on these results, we set a threshold to select the layers used for adaptation.}
    \label{fig:layer_analysis}
\end{figure}

In Figure~\ref{fig:layer_analysis}, we present the similarity results for layer selection that are discussed in Section~\ref{sec:3_2} in the main paper. The results show that the deeper layers of ResNet50 produce similar features when processing inputs with a domain shift (clean versus noise-injected), whereas VGG16 exhibits this behavior in its shallower layers. These observations align with~\cite{cadena2018diverse, yu2024domain, zhou2021domain, choi2022improving, wang2021domain}, which shows that early layers of VGG exhibit strong response invariance across domains, while ResNet’s lower layers are less invariant.

\section{Detection Performance}
\label{sup_sec:c}
In this section, we present the complete detection performance for each adaptation benchmark by reporting the AP of every foreground class. As shown in Table~\ref{tab:sup_1}, ~\ref{tab:sup_2}, ~\ref{tab:sup_3}, and~\ref{tab:sup_4}, we report the performance on the C2F, C2R, P2W, and P2C benchmarks, respectively. Note that since IRG does not report results on the C2R benchmark, we include the results obtained using the officially released code, as well as the results after integrating NGLS.

\section*{Additional tables and figures are provided on the following pages.}

\begin{table*}[]
    \centering
    \caption{\textbf{Cityscapes to Foggy Cityscapes (C2F).} Results for adaptation from the normal driving scene (Cityscapes) to the foggy driving scene (Foggy Cityscapes). We present the performance of baseline methods alongside the results obtained after integrating our approach. * indicates performance reproduced using the officially released code. The best performance is highlighted in \textbf{bold} for each method.}
    
    \resizebox{\textwidth}{!}{
    \begin{tabular}{c|c|c|ccccccc|c}
        \toprule
        & Method & person & rider & car & truck & bus & train & motor & bicycle & mAP \\
        \hline
        \hline
        \multirow{3}{*}{UDAOD} & CAT & 44.6 & 57.1 & 63.7 & 40.8 & 66 & 49.7 & 44.9 & 53 & \textbf{52.5} \\
        & CAT$^*$ (Baseline) & 45.9 & 57.2 & 64.3 & 38.9 & 63.2 & 50.5 & 40.5 & 53.8 & 51.8 \\
        & CAT + NGLS & 44.2 & 55.5 & 62.3 & 38.5 & 56.9 & 51.9 & 40.3 & 53.1 & 50.4 \\
        \hline
        \hline
        \multirow{9}{*}{SFOD} & DRU & 48.3 & 51.5 & 62.5 & 26.2 & 43.2 & 34.1 & 34.2 & 48.6 & 43.6 \\
        & DRU$^*$ (Baseline) & 47.8 & 50.7 & 63.3 & 24.6 & 40.1 & 34.9 & 34.5 & 47.6 & 42.9 \\
        & DRU + NGLS & 48 & 49.2 & 64.8 & 26.8 & 42.8 & 38.5 & 35 & 44.5 & \textbf{43.8} \\
        \cline{2-11}
        & IRG & 37.4 & 45.2 & 51.9 & 24.4 & 39.6 & 25.2 & 31.5 & 41.6 & 37.1 \\
        & IRG$^*$ (Baseline) & 35.9 & 44.2 & 51.5 & 24.1 & 41 & 31.3 & 29 & 40.3 & \textbf{37.2} \\
        & IRG + NGLS & 32.7 & 43.9 & 51.2 & 26.9 & 41.1 & 37.2 & 26.8 & 37.2 & 37.2 \\
        \cline{2-11}
        & PETS & 46.1 & 52.8 & 63.4 & 21.8 & 46.7 & 5.5 & 37.4 & 48.4 & 40.3 \\
        & PETS$^*$ (Baseline) & 45.9 & 52.4 & 63.4 & 19.9 & 47.8 & 7.2 & 36.9 & 47.5 & 40.1 \\
        & PETS + NGLS & 45.9 & 52.8 & 63.4 & 22.8 & 47.2 & 23.4 & 34.5 & 47.4 & \textbf{42.2} \\
        \bottomrule
    \end{tabular}
    }

    \label{tab:sup_1}
\end{table*}

\begin{table*}[]
    \centering
    \caption{\textbf{Cityscapes to Dusk Rainy (C2R).} Results for adaptation from the normal driving scene (Cityscapes) to the rainy driving (Dusk Rainy) scene (C2R). * : reproduced using official code.}
    \resizebox{\textwidth}{!}{
    \begin{tabular}{c|c|ccccccc|c}
    \toprule
    & Methods & person & rider & car & truck & bus & motor & bicycle & mAP \\
    \hline
    \hline
    \multirow{2}{*}{SFOD} & IRG$^*$ (Baseline) & 22.28 & 15.91 & 41.8 & 16.96 & 22.65 & 1.07 & 14.7 & 19.34 \\
    & IRG + NGLS & 22.82 & 15.91 & 45.22 & 15.33 & 20.4 & 4.07 & 13.06 & \textbf{19.54} \\
    \bottomrule
    \end{tabular}
    }
    \label{tab:sup_2}
\end{table*}

\begin{table*}[]
    \centering
    \caption{\textbf{PASCAL VOC to Watercolor (P2W).} Results of adaptation from realistic (PASCAL VOC) to artistic (Watercolor) images (P2W). * : reproduced using official code.}
    \resizebox{\textwidth}{!}{
    \begin{tabular}{c|c|cccccc|c}
        \toprule
         & Method & bike & bird & car & cat & dog & prsn & mAP \\
         \hline
         \hline
         & IRG & 75.9 & 52.5 & 50.8 & 30.8 & 38.7 & 69.2 & \textbf{53} \\
         SFOD & IRG$^*$ (Baseline) & 75.9 & 53.6 & 48.5 & 30.1 & 36.3 & 62 & 51 \\
         & IRG + NGLS & 79.7 & 49.8 & 49.2 & 30.7 & 33.9 & 63.6 & 51.2 \\
        \bottomrule
    \end{tabular}
    }
    \label{tab:sup_3}
\end{table*}

\begin{table*}[]
    \centering
    \caption{\textbf{PASCAL VOC to Clipart (P2C).} Results of adaptation from realistic (PASCAL VOC) to artistic (Clipart) images (P2C). * : reproduced using official code.}
    
    \resizebox{1.0\textwidth}{!}{
    \begin{tabular}{c|c|cccccccccccccccccccc|c}
        \toprule
         & Method & aero & bcycle & bird & boat & bottle & bus & car & cat & chair & cow & table & dog & horse & bike & prsn & plnt & sheep & sofa & train & tv & mAP \\
         \hline
         \hline
         & IRG & 20.3 & 47.3 & 27.3 & 19.7 & 30.5 & 54.2 & 36.2 & 10.3 & 35.1 & 20.6 & 20.2 & 12.3 & 28.7 & 53.1 & 47.5 & 42.4 & 9.09 & 21.1 & 42.3 & 50.3 & 31.5 \\
         SFOD & IRG$^*$ (Baseline) & 21.1 & 54.8 & 26.8 & 20.8 & 33.9 & 56.4 & 33.9 & 9 & 39.2 & 14.3 & 25.4 & 3.4 & 36.9 & 50.8 & 48 & 42.8 & 16.3 & 23.1 & 37.4 & 39.1 & \textbf{31.7} \\
         & IRG + NGLS & 24.5 & 51.4 & 25.2 & 19.6 & 30.3 & 54 & 35 & 9 & 35.2 & 6.2 & 21.6 & 4.9 & 31.2 & 51.5 & 49.1 & 43.4 & 18.1 & 14.3 & 37.1 & 40.8 & 30.1 \\
        \bottomrule
    \end{tabular}
    }
    \label{tab:sup_4}
\end{table*}

%% file: main.bib
@String(ECCV= {Eur. Conf. Comput. Vis.})

@String(ICASSP=	{ICASSP})

@String(ICLR = {Int. Conf. Learn. Represent.})

@String(AAAI = {AAAI})

@String(ECCV  = {ECCV})

@String(ICLR  = {ICLR})

@inproceedings{khanh2024dynamic,
  title={Dynamic retraining-updating mean teacher for source-free object detection},
  author={Khanh, Trinh Le Ba and Nguyen, Huy-Hung and Pham, Long Hoang and Tran, Duong Nguyen-Ngoc and Jeon, Jae Wook},
  booktitle={European Conference on Computer Vision},
  pages={328--344},
  year={2024},
  organization={Springer}
}

@inproceedings{liu2023periodically,
  title={Periodically exchange teacher-student for source-free object detection},
  author={Liu, Qipeng and Lin, Luojun and Shen, Zhifeng and Yang, Zhifeng},
  booktitle={Proceedings of the IEEE/CVF international conference on computer vision},
  pages={6414--6424},
  year={2023}
}

@article{chen2019detnas,
  title={Detnas: Backbone search for object detection},
  author={Chen, Yukang and Yang, Tong and Zhang, Xiangyu and Meng, Gaofeng and Xiao, Xinyu and Sun, Jian},
  journal={Advances in neural information processing systems},
  volume={32},
  year={2019}
}

@article{gao2019res2net,
  title={Res2net: A new multi-scale backbone architecture},
  author={Gao, Shang-Hua and Cheng, Ming-Ming and Zhao, Kai and Zhang, Xin-Yu and Yang, Ming-Hsuan and Torr, Philip},
  journal={IEEE transactions on pattern analysis and machine intelligence},
  volume={43},
  number={2},
  pages={652--662},
  year={2019},
  publisher={IEEE}
}

@inproceedings{liu2020cbnet,
  title={Cbnet: A novel composite backbone network architecture for object detection},
  author={Liu, Yudong and Wang, Yongtao and Wang, Siwei and Liang, TingTing and Zhao, Qijie and Tang, Zhi and Ling, Haibin},
  booktitle={Proceedings of the AAAI conference on artificial intelligence},
  volume={34},
  number={07},
  pages={11653--11660},
  year={2020}
}

@inproceedings{cordts2016cityscapes,
  title={The cityscapes dataset for semantic urban scene understanding},
  author={Cordts, Marius and Omran, Mohamed and Ramos, Sebastian and Rehfeld, Timo and Enzweiler, Markus and Benenson, Rodrigo and Franke, Uwe and Roth, Stefan and Schiele, Bernt},
  booktitle={Proceedings of the IEEE conference on computer vision and pattern recognition},
  pages={3213--3223},
  year={2016}
}

@article{sakaridis2018semantic,
  title={Semantic foggy scene understanding with synthetic data},
  author={Sakaridis, Christos and Dai, Dengxin and Van Gool, Luc},
  journal={International Journal of Computer Vision},
  volume={126},
  pages={973--992},
  year={2018},
  publisher={Springer}
}

@article{johnson2016driving,
  title={Driving in the matrix: Can virtual worlds replace human-generated annotations for real world tasks?},
  author={Johnson-Roberson, Matthew and Barto, Charles and Mehta, Rounak and Sridhar, Sharath Nittur and Rosaen, Karl and Vasudevan, Ram},
  journal={arXiv preprint arXiv:1610.01983},
  year={2016}
}

@article{everingham2010pascal,
  title={The pascal visual object classes (voc) challenge},
  author={Everingham, Mark and Van Gool, Luc and Williams, Christopher KI and Winn, John and Zisserman, Andrew},
  journal={International journal of computer vision},
  volume={88},
  number={2},
  pages={303--338},
  year={2010},
  publisher={Springer}
}

@inproceedings{inoue2018cross,
  title={Cross-domain weakly-supervised object detection through progressive domain adaptation},
  author={Inoue, Naoto and Furuta, Ryosuke and Yamasaki, Toshihiko and Aizawa, Kiyoharu},
  booktitle={Proceedings of the IEEE conference on computer vision and pattern recognition},
  pages={5001--5009},
  year={2018}
}

@inproceedings{wu2021vector,
  title={Vector-decomposed disentanglement for domain-invariant object detection},
  author={Wu, Aming and Liu, Rui and Han, Yahong and Zhu, Linchao and Yang, Yi},
  booktitle={Proceedings of the IEEE/CVF International Conference on Computer Vision},
  pages={9342--9351},
  year={2021}
}

@article{yu1805bdd100k,
  title={Bdd100k: a diverse driving video database with scalable annotation tooling. 2018},
  author={Yu, Fisher and Xian, Wenqi and Chen, Yingying and Liu, Fangchen and Liao, Mike and Madhavan, Vashisht and Darrell, Trevor},
  journal={arXiv preprint arXiv:1805.04687},
  year={1805}
}

@article{zhu2021detection,
  title={Detection and tracking meet drones challenge},
  author={Zhu, Pengfei and Wen, Longyin and Du, Dawei and Bian, Xiao and Fan, Heng and Hu, Qinghua and Ling, Haibin},
  journal={IEEE Transactions on Pattern Analysis and Machine Intelligence},
  volume={44},
  number={11},
  pages={7380--7399},
  year={2021},
  publisher={IEEE}
}

@inproceedings{du2023adaptive,
  title={Adaptive sparse convolutional networks with global context enhancement for faster object detection on drone images},
  author={Du, Bowei and Huang, Yecheng and Chen, Jiaxin and Huang, Di},
  booktitle={Proceedings of the IEEE/CVF conference on computer vision and pattern recognition},
  pages={13435--13444},
  year={2023}
}

@dataset{Uavdt,
  author={Dawei Du and Yuankai Qi and Hongyang Yu and Yifan Yang and Kaiwen Duan and Guorong Li and Weigang Zhang and Qingming Huang and Qi Tian},
  title={UAVDT Dataset},
  year={2018},
  url={https://sites.google.com/view/grli-uavdt/%E9%A6%96%E9%A1%B5}
}

@inproceedings{vs2023instance,
  title={Instance relation graph guided source-free domain adaptive object detection},
  author={VS, Vibashan and Oza, Poojan and Patel, Vishal M},
  booktitle={Proceedings of the IEEE/CVF conference on computer vision and pattern recognition},
  pages={3520--3530},
  year={2023}
}

@inproceedings{kennerley2024cat,
  title={Cat: Exploiting inter-class dynamics for domain adaptive object detection},
  author={Kennerley, Mikhail and Wang, Jian-Gang and Veeravalli, Bharadwaj and Tan, Robby T},
  booktitle={Proceedings of the IEEE/CVF Conference on Computer Vision and Pattern Recognition},
  pages={16541--16550},
  year={2024}
}

@article{ren2015faster,
  title={Faster r-cnn: Towards real-time object detection with region proposal networks},
  author={Ren, Shaoqing and He, Kaiming and Girshick, Ross and Sun, Jian},
  journal={Advances in neural information processing systems},
  volume={28},
  year={2015}
}

@article{zhu2020deformable,
  title={Deformable detr: Deformable transformers for end-to-end object detection},
  author={Zhu, Xizhou and Su, Weijie and Lu, Lewei and Li, Bin and Wang, Xiaogang and Dai, Jifeng},
  journal={arXiv preprint arXiv:2010.04159},
  year={2020}
}

@inproceedings{cadena2018diverse,
  title={Diverse feature visualizations reveal invariances in early layers of deep neural networks},
  author={Cadena, Santiago A and Weis, Marissa A and Gatys, Leon A and Bethge, Matthias and Ecker, Alexander S},
  booktitle={Proceedings of the European Conference on Computer Vision (ECCV)},
  pages={217--232},
  year={2018}
}

@inproceedings{yu2024domain,
  title={Domain-Specific Block Selection and Paired-View Pseudo-Labeling for Online Test-Time Adaptation},
  author={Yu, Yeonguk and Shin, Sungho and Back, Seunghyeok and Ko, Mihwan and Noh, Sangjun and Lee, Kyoobin},
  booktitle={Proceedings of the IEEE/CVF Conference on Computer Vision and Pattern Recognition},
  pages={22723--22732},
  year={2024}
}

@article{zhou2021domain,
  title={Domain generalization with mixstyle},
  author={Zhou, Kaiyang and Yang, Yongxin and Qiao, Yu and Xiang, Tao},
  journal={arXiv preprint arXiv:2104.02008},
  year={2021}
}

@inproceedings{choi2022improving,
  title={Improving test-time adaptation via shift-agnostic weight regularization and nearest source prototypes},
  author={Choi, Sungha and Yang, Seunghan and Choi, Seokeon and Yun, Sungrack},
  booktitle={European Conference on Computer Vision},
  pages={440--458},
  year={2022},
  organization={Springer}
}

@inproceedings{wang2021domain,
  title={Domain-specific suppression for adaptive object detection},
  author={Wang, Yu and Zhang, Rui and Zhang, Shuo and Li, Miao and Xia, YangYang and Zhang, XiShan and Liu, ShaoLi},
  booktitle={Proceedings of the IEEE/CVF conference on computer vision and pattern recognition},
  pages={9603--9612},
  year={2021}
}

@inproceedings{li2022source,
  title={Source-free object detection by learning to overlook domain style},
  author={Li, Shuaifeng and Ye, Mao and Zhu, Xiatian and Zhou, Lihua and Xiong, Lin},
  booktitle={Proceedings of the IEEE/CVF conference on computer vision and pattern recognition},
  pages={8014--8023},
  year={2022}
}

@inproceedings{li2022cross,
  title={Cross-domain adaptive teacher for object detection},
  author={Li, Yu-Jhe and Dai, Xiaoliang and Ma, Chih-Yao and Liu, Yen-Cheng and Chen, Kan and Wu, Bichen and He, Zijian and Kitani, Kris and Vajda, Peter},
  booktitle={Proceedings of the IEEE/CVF conference on computer vision and pattern recognition},
  pages={7581--7590},
  year={2022}
}

@inproceedings{huang2024blenda,
  title={Blenda: Domain adaptive object detection through diffusion-based blending},
  author={Huang, Tzuhsuan and Huang, Chen-Che and Ku, Chung-Hao and Chen, Jun-Cheng},
  booktitle={ICASSP 2024-2024 IEEE International Conference on Acoustics, Speech and Signal Processing (ICASSP)},
  pages={4075--4079},
  year={2024},
  organization={IEEE}
}

@inproceedings{cao2023contrastive,
  title={Contrastive mean teacher for domain adaptive object detectors},
  author={Cao, Shengcao and Joshi, Dhiraj and Gui, Liang-Yan and Wang, Yu-Xiong},
  booktitle={Proceedings of the IEEE/CVF conference on computer vision and pattern recognition},
  pages={23839--23848},
  year={2023}
}

@inproceedings{chu2023adversarial,
  title={Adversarial alignment for source free object detection},
  author={Chu, Qiaosong and Li, Shuyan and Chen, Guangyi and Li, Kai and Li, Xiu},
  booktitle={Proceedings of the AAAI conference on artificial intelligence},
  volume={37},
  number={1},
  pages={452--460},
  year={2023}
}

@inproceedings{li2021free,
  title={A free lunch for unsupervised domain adaptive object detection without source data},
  author={Li, Xianfeng and Chen, Weijie and Xie, Di and Yang, Shicai and Yuan, Peng and Pu, Shiliang and Zhuang, Yueting},
  booktitle={Proceedings of the AAAI Conference on Artificial Intelligence},
  volume={35},
  number={10},
  pages={8474--8481},
  year={2021}
}

@article{tarvainen2017mean,
  title={Mean teachers are better role models: Weight-averaged consistency targets improve semi-supervised deep learning results},
  author={Tarvainen, Antti and Valpola, Harri},
  journal={Advances in neural information processing systems},
  volume={30},
  year={2017}
}

@article{meng2022locating,
  title={Locating and editing factual associations in gpt},
  author={Meng, Kevin and Bau, David and Andonian, Alex and Belinkov, Yonatan},
  journal={Advances in neural information processing systems},
  volume={35},
  pages={17359--17372},
  year={2022}
}

@inproceedings{zhang2024overcoming,
  title={Overcoming generic knowledge loss with selective parameter update},
  author={Zhang, Wenxuan and Janson, Paul and Aljundi, Rahaf and Elhoseiny, Mohamed},
  booktitle={Proceedings of the IEEE/CVF Conference on Computer Vision and Pattern Recognition},
  pages={24046--24056},
  year={2024}
}

@inproceedings{wang2022exploring,
  title={Exploring domain-invariant parameters for source free domain adaptation},
  author={Wang, Fan and Han, Zhongyi and Gong, Yongshun and Yin, Yilong},
  booktitle={Proceedings of the IEEE/CVF conference on computer vision and pattern recognition},
  pages={7151--7160},
  year={2022}
}

@article{chen2022adaptformer,
  title={Adaptformer: Adapting vision transformers for scalable visual recognition},
  author={Chen, Shoufa and Ge, Chongjian and Tong, Zhan and Wang, Jiangliu and Song, Yibing and Wang, Jue and Luo, Ping},
  journal={Advances in Neural Information Processing Systems},
  volume={35},
  pages={16664--16678},
  year={2022}
}

@article{hu2022lora,
  title={Lora: Low-rank adaptation of large language models.},
  author={Hu, Edward J and Shen, Yelong and Wallis, Phillip and Allen-Zhu, Zeyuan and Li, Yuanzhi and Wang, Shean and Wang, Lu and Chen, Weizhu and others},
  journal={ICLR},
  volume={1},
  number={2},
  pages={3},
  year={2022}
}

@inproceedings{houlsby2019parameter,
  title={Parameter-efficient transfer learning for NLP},
  author={Houlsby, Neil and Giurgiu, Andrei and Jastrzebski, Stanislaw and Morrone, Bruna and De Laroussilhe, Quentin and Gesmundo, Andrea and Attariyan, Mona and Gelly, Sylvain},
  booktitle={International conference on machine learning},
  pages={2790--2799},
  year={2019},
  organization={PMLR}
}

@article{rebuffi2017learning,
  title={Learning multiple visual domains with residual adapters},
  author={Rebuffi, Sylvestre-Alvise and Bilen, Hakan and Vedaldi, Andrea},
  journal={Advances in neural information processing systems},
  volume={30},
  year={2017}
}

@inproceedings{shen2021partial,
  title={Partial is better than all: Revisiting fine-tuning strategy for few-shot learning},
  author={Shen, Zhiqiang and Liu, Zechun and Qin, Jie and Savvides, Marios and Cheng, Kwang-Ting},
  booktitle={Proceedings of the AAAI conference on artificial intelligence},
  volume={35},
  number={11},
  pages={9594--9602},
  year={2021}
}
